\PassOptionsToPackage{unicode}{hyperref}
\PassOptionsToPackage{hyphens}{url}
\documentclass[11pt,a4paper]{article}
\usepackage[margin=2.5cm]{geometry}
\usepackage{amsmath,amssymb}
\usepackage{lmodern}
\usepackage{iftex}
\ifPDFTeX
  \usepackage[T1]{fontenc}
  \usepackage[utf8]{inputenc}
  \usepackage{textcomp} % provide euro and other symbols
  \DeclareUnicodeCharacter{207B}{\ensuremath{^{-}}}
  \DeclareUnicodeCharacter{2078}{\ensuremath{^{8}}}
\else % if luatex or xetex
  \usepackage{unicode-math}
  \defaultfontfeatures{Scale=MatchLowercase}
  \defaultfontfeatures[\rmfamily]{Ligatures=TeX,Scale=1}
\fi
\IfFileExists{upquote.sty}{\usepackage{upquote}}{}
\IfFileExists{microtype.sty}{% use microtype if available
  \usepackage[]{microtype}
  \UseMicrotypeSet[protrusion]{basicmath} % disable protrusion for tt fonts
}{}
\usepackage{xcolor}
\IfFileExists{xurl.sty}{\usepackage{xurl}}{} % add URL line breaks if available
\IfFileExists{bookmark.sty}{\usepackage{bookmark}}{\usepackage{hyperref}}
\hypersetup{
  hidelinks,
  pdfcreator={LaTeX via pandoc}}
\usepackage{longtable,booktabs,array}
\usepackage{pdflscape}
\usepackage{calc} % for calculating minipage widths
\usepackage{etoolbox}
\makeatletter
\patchcmd\longtable{\par}{\if@noskipsec\mbox{}\fi\par}{}{}
\makeatother
\IfFileExists{footnotehyper.sty}{\usepackage{footnotehyper}}{\usepackage{footnote}}
\makesavenoteenv{longtable}
\usepackage{graphicx}
\makeatletter
\def\maxwidth{\ifdim\Gin@nat@width>\linewidth\linewidth\else\Gin@nat@width\fi}
\def\maxheight{\ifdim\Gin@nat@height>0.45\textheight 0.45\textheight\else\Gin@nat@height\fi}
\makeatother
\setkeys{Gin}{width=\maxwidth,height=\maxheight,keepaspectratio}
\makeatletter
\def\fps@figure{htbp}
\makeatother
\let\oldincludegraphics\includegraphics
\renewcommand{\includegraphics}[2][]{\begin{center}\oldincludegraphics[#1]{#2}\end{center}}
\newcommand{\tablefontsize}{\footnotesize}
\AtBeginEnvironment{longtable}{\tablefontsize}
\renewcommand{\_}{\textunderscore\allowbreak{}}
\ifLuaTeX
  \usepackage{selnolig}  % disable illegal ligatures
\fi

\author{}
\date{}

\begin{document}

\textbf{On the Validity of Machine Learning Evaluation for Gait-Based Parkinson's Disease Detection}

Alex Martinelli

Department of Data Science, Friedrich-Alexander-Universität Erlangen-Nürnberg (FAU), Nürnberger Str. 74, Erlangen, Germany

Corresponding author: Alex Martinelli, alex.martinelli@fau.de

ORCID: 0009-0002-6935-4475

\textbf{Abstract}

\textbf{Objective:} To evaluate why participant-disjoint splitting alone is insufficient for valid gait-based Parkinson's disease (PD) detection and quantify sensitivity to preprocessing and training-control protocols.

\textbf{Methods:} We audited released implementations, deterministically replayed partitions, reconstructed LPGNet, and benchmarked direct CNN and Mamba classifiers using the PhysioNet Gait in Parkinson's Disease database. The LPGNet factorial crossed global/fold-local linear-prediction fitting with outer-test/inner-only training control.

\textbf{Results:} Replays identified participant overlap in specific released code paths without reconstructing original published experiments. A single-split LSTM scored 92.50\% under recording-level and 83.08\% under participant-disjoint partitioning; changed evaluation-set composition makes this partition-sensitivity evidence, not an isolated overlap effect. LPGNet participant-level accuracies were 86.06\%, 84.24\%, 72.73\%, and 70.91\% for \texttt{global\_\_test}, \texttt{local\_\_test}, \texttt{global\_\_inner}, and \texttt{local\_\_inner}. Test-control exceeded corresponding inner-control protocols by 13.33 percentage points under both LP scopes. These complete-protocol contrasts include smaller core training without final refit and, for \texttt{local\_\_inner}, fewer LP-reference controls, so they cannot be attributed solely to outer-test exposure. Global-versus-local accuracy differed by 1.82 points under both control conditions, with paired participant-bootstrap intervals including zero; this small, uncertain difference does not make global preprocessing acceptable. On a separate curated cohort, CNN and Mamba seed-mean accuracies were 75.98\% and 73.50\%, with AUCs 0.824 and 0.820, showing no clear architectural advantage.

\textbf{Conclusions:} Valid gait-based PD evaluation requires protocol-complete reporting, fold-local data-dependent operations, and participant-level uncertainty; partition, preprocessing, and training-control independence must be maintained together.


\hypertarget{introduction}{%
\section{1 Introduction}\label{introduction}}

Vertical ground-reaction force (VGRF) recordings provide a non-invasive view of gait timing and foot loading, and have motivated many machine learning systems for Parkinson's disease (PD) detection. The clinical promise of these systems depends, however, on a prior methodological question: does a reported score estimate performance for a previously unseen participant, or does it partly reflect repeated recordings, preprocessing statistics, or optimisation decisions that involved that participant? A model can have a carefully designed architecture and still receive an invalid performance estimate.

Participant-disjoint splitting is the first safeguard. VGRF datasets often contain several recordings per person, and adjacent windows within a recording are strongly dependent. Random recording or window partitions can therefore place highly similar measurements from one individual in both development and evaluation. This changes the target from unseen-participant detection to a mixture of participant recognition and disease classification. Prior work on subject-dependent bias and cross-validation with grouped observations documents related failure modes {[}1,2{]}. Yet grouping the final partition is not sufficient. Any operation that learns from the data (feature normalisation, filter or representation estimation, model selection, checkpoint selection, early stopping, learning-rate scheduling, and threshold tuning) can reintroduce information from an outer-test participant after the split has been declared participant-disjoint.

This problem is especially important for methods whose preprocessing encodes a reference population. LPGNet fits a linear-prediction (LP) model to control gait and classifies the resulting residuals {[}3{]}. If that reference model is fitted once using controls from the complete dataset, outer-test controls influence every feature map. Similarly, if outer-test predictions are used to monitor validation loss and select the stopping epoch, the test set participates in training control even when its gradients are never computed. Neither mechanism is repaired by participant-disjoint outer folds alone.

We study these issues as a problem of evaluation validity rather than as a search for a new architecture. Our analysis uses one public multi-study gait resource and three connected empirical components: source-level and metadata-level audits, a controlled LPGNet reconstruction, and direct CNN and Mamba benchmarks under participant-independent development. The central claim is deliberately narrow: performance estimates are meaningful only together with the complete information flow that produced them. We formulate evaluation independence as a conjunction of three requirements: participant-level partition independence, preprocessing independence, and training-control independence. These requirements describe distinct information pathways that must be controlled together; our experiments provide complementary demonstrations of their relevance rather than isolated causal estimates of each pathway.

The contributions are:

\begin{enumerate}
\def\labelenumi{\arabic{enumi}.}
\item
  \textbf{Three-level evaluation-independence framework.} We formalise participant-level partition independence, preprocessing independence, and training-control independence as joint requirements for unseen-participant evaluation, and use them to organise the audit and experimental evidence.
\item
  \textbf{Reproducibility and participant-overlap audit.} We inspect released implementations, pin the examined revisions, and deterministically replay relevant fold constructors using study-qualified participant IDs. We separate what these experiments establish about released code paths from what cannot be inferred about the original publications.
\item
  \textbf{Controlled evaluation study.} We reconstruct LPGNet and cross two LP-fitting scopes (global or fold-local) with two training-control scopes (outer-test or inner-only). The factorial design quantifies sensitivity to complete evaluation protocols and exposes where independence is lost, without isolating a separate causal effect for each requirement.
\item
  \textbf{Participant-independent direct-model reference.} We evaluate direct CNN and Mamba classifiers using grouped outer evaluation, inner-only development, participant-level aggregation, and multiple training seeds. We report the cohorts and protocol differences that prevent these results from being treated as matched comparisons with the LPGNet factorial study.
\end{enumerate}

The results show observed differences between complete released-style/test-control and inner-only/core-training LPGNet protocols, a small and uncertain global-versus-local accuracy difference, and moderate performance for direct models under participant-independent development. The complete-protocol contrasts cannot be attributed solely to outer-test exposure, and the uncertain LP-scope contrast does not make global preprocessing acceptable. Nor do we claim that the study establishes a universally superior classifier. Instead, it provides a reproducible example of how evaluation design can alter reported conclusions and a concrete protocol for more defensible evaluation.

\hypertarget{related-work}{%
\subsection{1.1 Related Work}\label{related-work}}

\hypertarget{gait-based-parkinsons-detection}{%
\subsubsection{1.1.1 Gait-based Parkinson's detection}\label{gait-based-parkinsons-detection}}

The PhysioNet Gait in Parkinson's Disease database combines the Ga, Ju, and Si studies and contains dual-foot VGRF recordings, study metadata, and clinical annotations {[}4,5,6,7{]}. It has been used with spectral, nonlinear, and hand-engineered gait features {[}4,8,9{]}, as well as convolutional and recurrent neural networks {[}10,11,12{]}. Subsequent work has investigated temporal convolutions, hybrid transformers, attention, and multi-branch representations {[}13,14,15,16{]}. These approaches address a difficult small-cohort problem, but their numerical results are comparable only when the recording inventory, participant grouping, preprocessing, model selection, and aggregation unit are also comparable.

LPGNet is particularly relevant because its representation is learned before the neural classifier. Alle and Priyakumar {[}3{]} filter and decimate the VGRF signals, fit an order-11 LP model to control recordings, and classify LP residuals with a compact convolutional network. The LP filter defines a control-trained model of predictable gait dynamics; residuals can contain pathological departures, but also ordinary variability, measurement noise, nonstationarity, and LP model error. They should not be interpreted as a disease-specific signal by construction. The reference population and the data used to fit it are therefore part of the evaluation protocol, not merely an implementation detail.

\hypertarget{grouped-evaluation-model-selection-and-information-leakage}{%
\subsubsection{1.1.2 Grouped evaluation, model selection, and information leakage}\label{grouped-evaluation-model-selection-and-information-leakage}}

Grouped or blocked evaluation is appropriate when the deployment target is a new observational unit rather than another dependent measurement from a known unit. Saeb et al. {[}1{]} showed that ignoring subject grouping can produce biased estimates in human activity recognition, while Chaibub Neto et al. {[}2{]} demonstrated how subject characteristics can influence diagnostic predictions. In gait, recording-level and window-level random splits create an analogous risk because participant identity is repeated across observations.

A second line of work concerns selection bias. Varma and Simon {[}17{]} showed that using cross-validation both to select a classifier and to report its error can be optimistic, and Cawley and Talbot {[}18{]} formalised the need to perform model selection internally within each outer evaluation trial. The same principle applies to operations sometimes treated as routine optimisation: early stopping and learning-rate scheduling select an effective hypothesis using validation loss. If that loss is computed on outer-test recordings, those recordings have contributed to model development even if they were excluded from gradient updates.

We use \emph{participant leakage} as an umbrella term for information flow that undermines unseen-participant evaluation. It includes direct overlap of a participant across development and evaluation, test-dependent preprocessing, and outer-test-dependent training control. These mechanisms are distinct from ordinary statistical uncertainty. A valid protocol can still yield an imprecise estimate on a small cohort, whereas an invalid protocol can yield a narrow but optimistic estimate.

\hypertarget{auditing-released-implementations}{%
\subsubsection{1.1.3 Auditing released implementations}\label{auditing-released-implementations}}

Reproducibility requires more than a public repository. A useful audit must identify the exact revision, entry point, input inventory, partition unit, and code path actually exercised. It must also distinguish three questions: whether the released source permits leakage, whether a deterministic replay produces overlap under specified metadata inputs, and whether the original paper's reported experiment used that path with those inputs. The first two can be answered by source inspection and replay; the third often requires original fold manifests or random states that are not released. Our audit accordingly makes conditional claims about released implementations and does not assign a single leakage status to every result in a paper.

\hypertarget{materials-and-methods}{%
\section{2 Materials and Methods}\label{materials-and-methods}}

\hypertarget{dataset-and-evaluation-protocol}{%
\subsection{2.1 Dataset and Evaluation Protocol}\label{dataset-and-evaluation-protocol}}

\hypertarget{dataset-identities-and-recordings}{%
\subsubsection{2.1.1 Dataset, identities, and recordings}\label{dataset-identities-and-recordings}}

\hypertarget{contributing-studies.}{%
\paragraph{Contributing studies.}\label{contributing-studies.}}

The PhysioNet Gait in Parkinson's Disease database {[}7{]} contains recordings from 93 people with Parkinson's disease (PD) and 73 healthy controls (HC). The database combines three contributing studies rather than one homogeneous acquisition protocol, identified by the study prefixes \texttt{Ga}, \texttt{Ju}, and \texttt{Si}. Table~1 summarizes their source protocols and demographic counts.

\noindent\textbf{Tab. 1.} Contributing studies and participant counts in the described 166-person demographic cohort. A source-study label does not, by itself, identify the walking condition of every released file.

\begin{longtable}[]{@{}
  >{\raggedright\arraybackslash}p{(\columnwidth - 8\tabcolsep) * \real{0.1000}}
  >{\raggedright\arraybackslash}p{(\columnwidth - 8\tabcolsep) * \real{0.2501}}
  >{\raggedright\arraybackslash}p{(\columnwidth - 8\tabcolsep) * \real{0.0700}}
  >{\raggedright\arraybackslash}p{(\columnwidth - 8\tabcolsep) * \real{0.0700}}
  >{\raggedright\arraybackslash}p{(\columnwidth - 8\tabcolsep) * \real{0.5099}}@{}}
% (duplicate of Tab. paragraph) \caption{Contributing studies and participant counts in the described 166-person demographic cohort. A source-study label does not, by itself, identify the walking condition of every released file.}\tabularnewline
\toprule
\begin{minipage}[b]{\linewidth}\raggedright
\textbf{Prefix}
\end{minipage} & \begin{minipage}[b]{\linewidth}\raggedright
\textbf{Source study}
\end{minipage} & \begin{minipage}[b]{\linewidth}\raggedright
\textbf{PD}
\end{minipage} & \begin{minipage}[b]{\linewidth}\raggedright
\textbf{HC}
\end{minipage} & \begin{minipage}[b]{\linewidth}\raggedright
\textbf{Protocol context}
\end{minipage} \\
\midrule
\endfirsthead
\toprule
\begin{minipage}[b]{\linewidth}\raggedright
\textbf{Prefix}
\end{minipage} & \begin{minipage}[b]{\linewidth}\raggedright
\textbf{Source study}
\end{minipage} & \begin{minipage}[b]{\linewidth}\raggedright
\textbf{PD}
\end{minipage} & \begin{minipage}[b]{\linewidth}\raggedright
\textbf{HC}
\end{minipage} & \begin{minipage}[b]{\linewidth}\raggedright
\textbf{Protocol context}
\end{minipage} \\
\midrule
\endhead
\texttt{Ga} & Yogev et al. {[}4{]} & 29 & 18 & Dual-task gait; explicitly marked files include serial-seven subtraction. \\
\texttt{Ju} & Hausdorff et al. {[}6{]} & 29 & 26 & Study of rhythmic auditory stimulation (RAS) and gait variability. \\
\texttt{Si} & Frenkel-Toledo et al. {[}5{]} & 35 & 29 & Study of treadmill walking as an external pacemaker. \\
Total & & 93 & 73 & \\
\bottomrule
\end{longtable}

\hypertarget{participant-characteristics.}{%
\paragraph{Participant characteristics.}\label{participant-characteristics.}}

Study metadata provide diagnosis, age, sex, and clinical scores where available. Hoehn--Yahr (HY) stage is a severity annotation for PD participants, not a control label: controls are not HY~0. The demographic characteristics and diagnostic-group distribution of the cohort are summarized in Tables~2 and~3, respectively.

\noindent\textbf{Tab. 2.} Demographics of the 166 participants in the PhysioNet metadata {[}7{]}. Continuous values are mean ± sample SD (number observed); missing values are not imputed. Height is in metres: Ju values recorded in centimetres were divided by 100; Ga and Si values were already in metres.

\begin{longtable}[]{@{}
  >{\raggedright\arraybackslash}p{(\columnwidth - 8\tabcolsep) * \real{0.2798}}
  >{\raggedright\arraybackslash}p{(\columnwidth - 8\tabcolsep) * \real{0.1800}}
  >{\raggedright\arraybackslash}p{(\columnwidth - 8\tabcolsep) * \real{0.1800}}
  >{\raggedright\arraybackslash}p{(\columnwidth - 8\tabcolsep) * \real{0.1800}}
  >{\raggedright\arraybackslash}p{(\columnwidth - 8\tabcolsep) * \real{0.1800}}@{}}
% (duplicate of Tab. paragraph) \caption{Demographics of the 166 participants in the PhysioNet metadata {[}7{]}. Continuous values are mean ± sample SD (number observed); missing values are not imputed. Height is in metres: Ju values recorded in centimetres were divided by 100; Ga and Si values were already in metres.}\tabularnewline
\toprule
\begin{minipage}[b]{\linewidth}\raggedright
\textbf{Characteristic}
\end{minipage} & \begin{minipage}[b]{\linewidth}\raggedright
\textbf{HC}
\end{minipage} & \begin{minipage}[b]{\linewidth}\raggedright
\textbf{PD (H\&Y=2)}
\end{minipage} & \begin{minipage}[b]{\linewidth}\raggedright
\textbf{PD (H\&Y=2.5)}
\end{minipage} & \begin{minipage}[b]{\linewidth}\raggedright
\textbf{PD (H\&Y=3)}
\end{minipage} \\
\midrule
\endfirsthead
\toprule
\begin{minipage}[b]{\linewidth}\raggedright
\textbf{Characteristic}
\end{minipage} & \begin{minipage}[b]{\linewidth}\raggedright
\textbf{HC}
\end{minipage} & \begin{minipage}[b]{\linewidth}\raggedright
\textbf{PD (H\&Y=2)}
\end{minipage} & \begin{minipage}[b]{\linewidth}\raggedright
\textbf{PD (H\&Y=2.5)}
\end{minipage} & \begin{minipage}[b]{\linewidth}\raggedright
\textbf{PD (H\&Y=3)}
\end{minipage} \\
\midrule
\endhead
Number of subjects & 73 & 55 & 28 & 10 \\
Age (years) & 63.7 ± 8.6 (73) & 64.2 ± 9.6 (55) & 68.8 ± 7.6 (28) & 70.8 ± 11.2 (10) \\
Sex (M/F) & 40/33 & 36/19 & 16/12 & 6/4 \\
Height (m) & 1.68 ± 0.09 (73) & 1.68 ± 0.08 (53) & 1.68 ± 0.09 (28) & 1.63 ± 0.10 (9) \\
Weight (kg) & 72.8 ± 12.3 (72) & 73.2 ± 12.2 (55) & 73.1 ± 11.4 (27) & 65.6 ± 11.2 (9) \\
\bottomrule
\end{longtable}

\noindent\textbf{Tab. 3.} Distribution of subjects by diagnosis and disease severity

\begin{longtable}[]{@{}
  >{\raggedright\arraybackslash}p{(\columnwidth - 6\tabcolsep) * \real{0.3398}}
  >{\raggedright\arraybackslash}p{(\columnwidth - 6\tabcolsep) * \real{0.2400}}
  >{\raggedright\arraybackslash}p{(\columnwidth - 6\tabcolsep) * \real{0.1800}}
  >{\raggedright\arraybackslash}p{(\columnwidth - 6\tabcolsep) * \real{0.2401}}@{}}
% (duplicate of Tab. paragraph) \caption{Distribution of subjects by diagnosis and disease severity}\tabularnewline
\toprule
\begin{minipage}[b]{\linewidth}\raggedright
\textbf{Group}
\end{minipage} & \begin{minipage}[b]{\linewidth}\raggedright
\textbf{Number of subjects}
\end{minipage} & \begin{minipage}[b]{\linewidth}\raggedright
\textbf{Percentage}
\end{minipage} & \begin{minipage}[b]{\linewidth}\raggedright
\textbf{H\&Y stage}
\end{minipage} \\
\midrule
\endfirsthead
\toprule
\begin{minipage}[b]{\linewidth}\raggedright
\textbf{Group}
\end{minipage} & \begin{minipage}[b]{\linewidth}\raggedright
\textbf{Number of subjects}
\end{minipage} & \begin{minipage}[b]{\linewidth}\raggedright
\textbf{Percentage}
\end{minipage} & \begin{minipage}[b]{\linewidth}\raggedright
\textbf{H\&Y stage}
\end{minipage} \\
\midrule
\endhead
Healthy controls & 73 & 44\% & -- \\
PD (Mild) & 55 & 33\% & 2.0 \\
PD (Medium) & 28 & 17\% & 2.5 \\
PD (High) & 10 & 6\% & 3.0 \\
Total & 166 & 100\% & -- \\
\bottomrule
\end{longtable}

\hypertarget{signal-acquisition.}{%
\paragraph{Signal acquisition.}\label{signal-acquisition.}}

Participants typically walked for approximately two minutes, and the gait signals were sampled at 100~Hz. They were acquired using eight force sensors beneath each foot, capturing plantar loading across the heel, mid-foot, and forefoot. Figure~1 illustrates their placement. The official recording format specifies 19 columns: time, eight left-foot force channels, eight right-foot force channels, and the total force beneath each foot. Removing time leaves 18 force channels.

\includegraphics{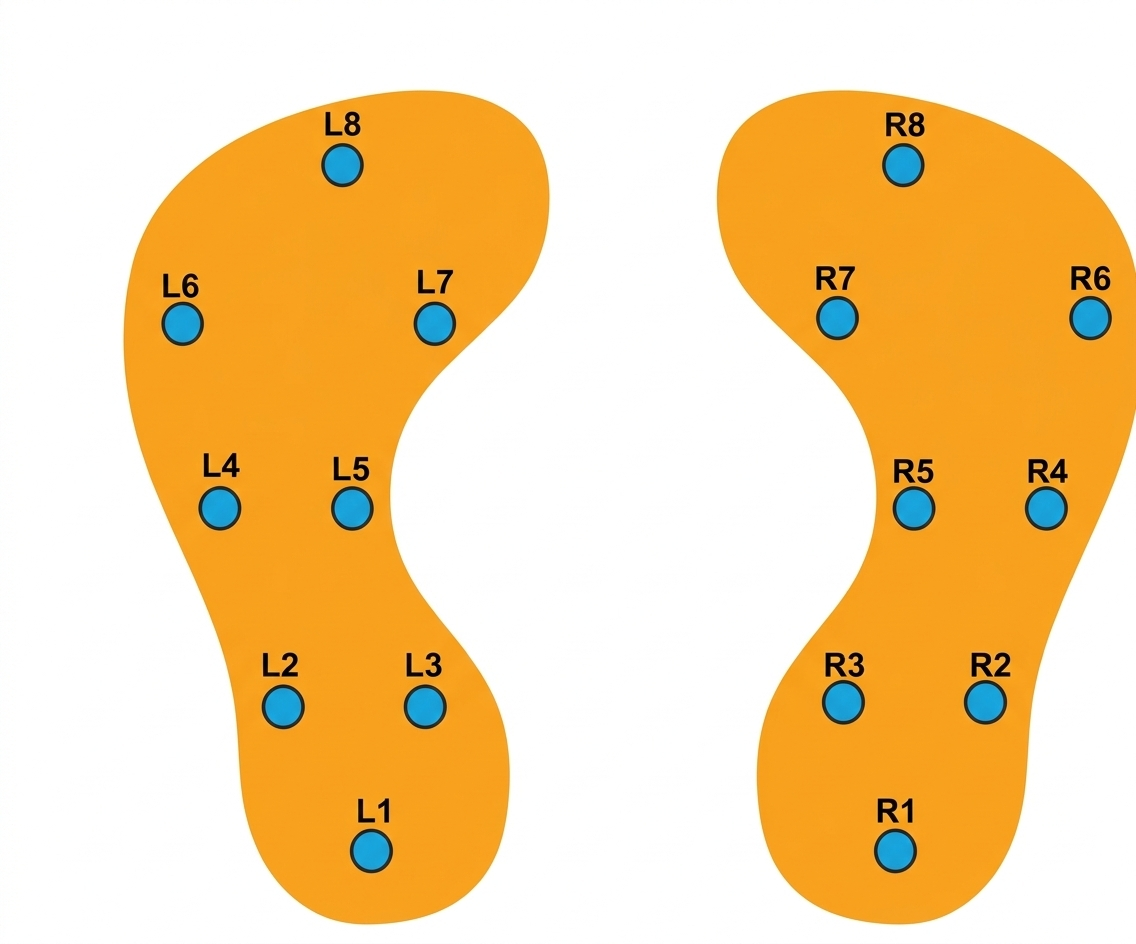}

\noindent\textbf{Fig. 1.} Placement of the force sensors beneath the left and right foot. Eight sensors are located under each foot, covering the heel, mid-foot, and forefoot regions.

\hypertarget{recordings-and-walking-conditions.}{%
\paragraph{Recordings and walking conditions.}\label{recordings-and-walking-conditions.}}

The distinction between source protocol and released walking condition is important for interpreting later subgroup errors. In the official filename specification, walk number \texttt{01} denotes usual walking, and \texttt{Ga} walk number \texttt{10} explicitly denotes dual-task walking with serial-seven subtraction. Other numeric walk suffixes distinguish trials but are not assigned condition labels by that specification. Thus, we do not infer that every \texttt{Ju} recording was collected during RAS, or that a \texttt{Si} recording was collected on a treadmill, merely from its study prefix. In particular, the released \texttt{Si} recordings use walk number \texttt{01}, whereas \texttt{Ju} PD recordings span walk numbers \texttt{01} through \texttt{07}. Unless independently documented, these suffixes are treated as repeated walking trials, not as invented intervention-state labels.

This structure creates several sources of within- and between-participant variation. A participant can contribute repeated usual walks, and eligible \texttt{Ga} participants can additionally contribute a dual-task walk. The source studies can also differ in cohort composition and acquisition context. These factors make study- and condition-dependent error patterns plausible, but do not establish them as causal effects. Study and walking-condition analyses are performed only after model selection and outer evaluation.

\hypertarget{participant-identities-and-inventories.}{%
\paragraph{Participant identities and inventories.}\label{participant-identities-and-inventories.}}

Participant identity is qualified by study prefix because numeric identifiers recur across studies. All grouping, overlap checks, and bootstrap resampling use these qualified IDs. We also distinguish participants from recordings. Table~4 maps the three inventory descriptions used in this paper; the counts answer different questions and must not be interchanged.

\noindent\textbf{Tab. 4.} Cohort and protocol map. Demographic counts describe people represented in the metadata. The official sensor inventory is used for the LPGNet audit and factorial experiments. The curated direct-model inventory applies the released exclusions and counts one within-identity duplicate once. Direct CNN/Mamba and LPGNet numbers are not matched leaderboard entries.

\begin{longtable}[]{@{}
  >{\raggedright\arraybackslash}p{(\columnwidth - 8\tabcolsep) * \real{0.2200}}
  >{\raggedright\arraybackslash}p{(\columnwidth - 8\tabcolsep) * \real{0.1201}}
  >{\raggedright\arraybackslash}p{(\columnwidth - 8\tabcolsep) * \real{0.1201}}
  >{\raggedright\arraybackslash}p{(\columnwidth - 8\tabcolsep) * \real{0.1400}}
  >{\raggedright\arraybackslash}p{(\columnwidth - 8\tabcolsep) * \real{0.3999}}@{}}
% (duplicate of Tab. paragraph) \caption{Cohort and protocol map. Demographic counts describe people represented in the metadata. The official sensor inventory is used for the LPGNet audit and factorial experiments. The curated direct-model inventory applies the released exclusions and counts one within-identity duplicate once. Direct CNN/Mamba and LPGNet numbers are not matched leaderboard entries.}\tabularnewline
\toprule
\begin{minipage}[b]{\linewidth}\raggedright
\textbf{Analysis}
\end{minipage} & \begin{minipage}[b]{\linewidth}\raggedright
\textbf{Recordings}
\end{minipage} & \begin{minipage}[b]{\linewidth}\raggedright
\textbf{Participants}
\end{minipage} & \begin{minipage}[b]{\linewidth}\raggedright
\textbf{PD / control}
\end{minipage} & \begin{minipage}[b]{\linewidth}\raggedright
\textbf{Protocol role}
\end{minipage} \\
\midrule
\endfirsthead
\toprule
\begin{minipage}[b]{\linewidth}\raggedright
\textbf{Analysis}
\end{minipage} & \begin{minipage}[b]{\linewidth}\raggedright
\textbf{Recordings}
\end{minipage} & \begin{minipage}[b]{\linewidth}\raggedright
\textbf{Participants}
\end{minipage} & \begin{minipage}[b]{\linewidth}\raggedright
\textbf{PD / control}
\end{minipage} & \begin{minipage}[b]{\linewidth}\raggedright
\textbf{Protocol role}
\end{minipage} \\
\midrule
\endhead
Demographic description & -- & 166 & 93 / 73 & Metadata-level cohort description \\
LPGNet audit and factorial & 306 & 165 & 93 / 72 & Official sensor inventory; fold seed 0; one factorial seed schedule \\
Direct CNN and Mamba & 292 & 161 & 90 / 71 & Curated inventory; split seed 42; three training seeds \\
\bottomrule
\end{longtable}

Of the 165 identifiers in the sensor inventory, 54 contribute more than one recording. The demographic workbook lists one additional control. We audited all 306 recordings by grouping identical SHA-256 hashes of the 18 force channels (time excluded; little-endian 64-bit values). Two pairs spanned identifiers: GaPt17\_02 and GaPt18\_01 both carried PD labels; JuCo26\_01 and JuPt01\_01 carried opposite labels. A third pair, JuPt29\_02 and JuPt29\_03, shared one identifier. LPGNet retained all three pairs to reproduce the released inventory. The direct benchmark excluded all 13 recordings of the four ambiguous identifiers and counted the within-identifier duplicate once, leaving 292 recordings.

We checked these pairs against the archived LPGNet outer folds and replayed the specified 15\% inner split. With folds numbered 0--9 as in Section 2.4.2, the Ga pair crossed core training and inner validation in fold 0, and core training and outer test in folds 5 and 8. The conflicting-label Ju pair crossed core training and inner validation in folds 4 and 6, core training and outer test in fold 1, and inner validation and outer test in fold 8. Thus, at least one pair crossed a partition boundary in six of ten folds; none occupied all three partitions in one fold. The within-identifier pair always stayed together.

\hypertarget{evaluation-targets-and-information-independence}{%
\subsubsection{2.1.2 Evaluation targets and information independence}\label{evaluation-targets-and-information-independence}}

The target is binary PD detection for a participant whose recordings were not used in model development. For each outer fold, all recordings of a set of participants form the outer test set. The remaining participants form the outer training pool. A valid primary pipeline must satisfy three conditions:

\begin{enumerate}
\def\labelenumi{\arabic{enumi}.}
\item
  \textbf{Partition independence:} no outer-test participant occurs in fitting, validation, or model selection.
\item
  \textbf{Preprocessing independence:} every data-dependent preprocessing object is estimated from the permitted outer-training data only and then applied unchanged to evaluation recordings.
\item
  \textbf{Training-control independence:} outer-test predictions do not govern checkpoint selection, early stopping, learning-rate scheduling, architecture or hyperparameter selection, or decision-threshold tuning.
\end{enumerate}

These conditions are conjunctive: satisfying one or two does not compensate for failure of another. They are requirements on information flow, not three independent causal factors whose effects can be inferred from each demonstration separately.

Training control is used here in a precise operational sense. It denotes data that determine when optimisation stops or which checkpoint and optimisation trajectory are retained. Outer-test early stopping is therefore a form of test participation even when the outer-test set is not used for backpropagation. Inner-only control requires a participant-disjoint development partition drawn from the outer-training pool. Unless a final refit is explicitly performed, this also means that the retained model is trained on a core subset rather than on every outer-training participant.

\hypertarget{metrics-and-uncertainty}{%
\subsubsection{2.1.3 Metrics and uncertainty}\label{metrics-and-uncertainty}}

The primary estimand is pooled out-of-fold (OOF) performance for a previously unseen participant. For the direct models, we average window probabilities within each recording. LPGNet instead applies its recording head to the full recording. In both experiments, we then average recording probabilities within each participant and give each participant equal weight. Tables 10 (165 participants) and 18 (161 participants per model and seed) report accuracy, balanced accuracy, macro-F1, sensitivity, specificity, ROC AUC, log loss and binary Brier score. PD is the positive class; probabilities of 0.5 or greater are classified as PD without threshold tuning. Macro-F1 is the unweighted mean of the two class-specific F1 scores. Brier score is the mean squared difference between participant probability and binary outcome (PD = 1; control = 0). Table 9 retains the published recording-level estimand and reports PD-class F1, not macro-F1.

Pooled participant-level metrics are not interchangeable with means of recording-level fold scores. Fold sizes and class proportions differ, and pooled OOF AUC need not equal mean fold AUC. Where published-style LPGNet numbers are reproduced, we report the corresponding recording-level fold-mean estimand separately and label it explicitly.

For the LPGNet factorial study, percentile intervals are obtained by resampling participants within their observed class with replacement, using 1,000 replicates and random seed 2028. Paired contrasts resample the same participants in both conditions. These intervals are conditional on the fitted OOF predictions: they describe participant resampling variability but do not include model refitting, new outer splits, new training seeds, or external-site variation. Fold standard deviations describe heterogeneity across folds, not confidence intervals. The direct benchmark reports seed means and ranges over training seeds 42, 123, and 2026; neither experiment establishes population-level clinical generalisation.

\hypertarget{audit-of-existing-implementations}{%
\subsection{2.2 Audit of Existing Implementations}\label{audit-of-existing-implementations}}

\hypertarget{scope-and-deterministic-partition-replay}{%
\subsubsection{2.2.1 Scope and deterministic partition replay}\label{scope-and-deterministic-partition-replay}}

The audit combines source inspection, pinned revisions, and deterministic metadata replay. Public repository availability alone does not determine whether a numerical overlap count can be established. Such a count requires the split unit, input inventory, ordering convention, and fold arithmetic. Appendix~A lists the examined revisions, files, and reconstruction limits.

We first inspect the official implementations accompanying El Maachi et al. {[}10{]} and Naimi et al. {[}13{]}. Both create lists of recording files, shuffle those lists, and append a cumulative segment-count boundary after processing each file. Arrays whose names refer to patients therefore index recordings in these paths. The fold routine partitions the boundaries without first merging files by participant identifier. Retrieving a label by participant ID does not itself group that participant's recordings.

To test the missing invariant without retraining the released networks, we independently re-express the control-branch fold arithmetic on the official filename inventory. If \(N_{c}\) selected control recordings each contribute at least one segment, the cumulative boundary array has \(N_{c} + 1\) entries. For ten folds, the code uses width

\[q = \left\lfloor \left( N_{c} + 1 \right)/10 \right\rfloor,\quad\quad\mathcal{V}_{k} = F\left\lbrack kq:(k + 1)q \right\rbrack,\]

where \(F\) is the shuffled recording list. The replay uses a fresh Python pseudorandom generator with audit seed 42 for each control subset and examines fold zero. This is an explicitly chosen audit seed, not a reconstruction of a publication's random state. The convolutional Transformer loader selects only controls with the \texttt{Ga} prefix, so its replay uses that subset. For the grouped control, complete participant groups are allocated instead. Indices are zero-based: fold k starts at kq and ends just before (k + 1)q. For the fold-zero audit, 92 and 38 control recordings therefore give widths of 9 and 3, respectively.

The same metadata-only approach applies to additional recording-level implementations. Nguyen et al. {[}12{]}, Naimi et al. {[}14{]}, and Zhang et al. {[}19{]} select all 92 control recordings, whereas Naimi et al. {[}15{]} selects the 38 \texttt{Ga} controls. Their boundary lengths and fold-zero slicing match the corresponding cases above. SubGaitNet retains all 306 recordings with official demographic labels, applies an initial NumPy shuffle, and then applies five-fold shuffled \texttt{KFold}. For this path, the official inventory is sorted before NumPy seed 42 is applied, making the audit partition deterministic.

\hypertarget{controlled-partition-sensitivity-with-a-fixed-lstm-design}{%
\subsection{2.3 Controlled partition sensitivity with a fixed LSTM: design}\label{controlled-partition-sensitivity-with-a-fixed-lstm-design}}

The deterministic audit establishes that participant overlap is possible in the released constructors; it does not by itself measure whether that overlap affects a trained classifier. We therefore ask a deliberately minimal version of that question: does the partition unit alone change the score of a low-capacity model on otherwise identical data? A 64-hidden-unit LSTM {[}20{]} is chosen for this purpose precisely because it is far below the capacity of published gait classifiers. If the partition unit shifts the score of such a model, the effect cannot be attributed to architectural complexity or representational capacity.

Both arms use the same architecture, training configuration, nominal 80/20 development/evaluation ratio, and split seed. In the recording-level arm, recordings from one participant can occur in both partitions; in the participant-disjoint arm, every recording from a participant is assigned to exactly one partition. Grouping changes which participants populate the evaluation set, so the contrast measures sensitivity to the complete partition policy rather than the isolated contribution of overlap.

\hypertarget{lpgnet-evaluation-and-factorial-analysis}{%
\subsection{2.4 LPGNet Evaluation and Factorial Analysis}\label{lpgnet-evaluation-and-factorial-analysis}}

\hypertarget{residual-representation-and-implementation-reconstruction}{%
\subsubsection{2.4.1 Residual representation and implementation reconstruction}\label{residual-representation-and-implementation-reconstruction}}

LPGNet combines control-trained LP residuals with a compact two-stage convolutional classifier {[}3{]}. After a two-tap moving-average filter and decimation from 100 to 50~Hz, an order-11 predictor is fitted separately for each sensor channel. For channel \(c\),

\[e_{t}^{(c)} = x_{t}^{(c)} - {\widehat{x}}_{t}^{(c)},\quad\quad{\widehat{x}}_{t}^{(c)} = \sum_{j = 1}^{11}{a_{c,j}x_{t - j}^{(c)}}.\]

Here x is the filtered, decimated force signal, the hat denotes the one-step prediction, and e is the unscaled prediction error. The network input is e divided by the channel's reference scale (sample standard deviation of the zero-padded, concatenated fitting-control series, plus 10⁻⁸). The same coefficients and scale are applied to every recording in the arm. Residuals capture departures from the reference, including noise and ordinary gait variability; they are not disease-specific by construction.

The window classifier uses 100 samples at 50 Hz and a stride of 50. For a recording of length L, a zero-based start s is retained only if s + 100 \textless{} L; an otherwise complete window ending exactly at the boundary is omitted, as in the released code. A separable-convolution backbone uses kernel widths 7, 5 and 3 and channel widths 32, 32 and 64. The second stage freezes the backbone and trains a new dropout and sigmoid head on wrap-padded recordings with label-smoothed binary cross-entropy. The window classifier has 4,735 parameters (4,479 trainable); including 198 LP coefficients gives 4,933.

Our reconstruction preserves the released \texttt{valid} separable-convolution padding, exact-ending window exclusion, two-stage Keras training, and recording stage wrap padding. Participant identity is study-qualified, and every recording and window from one person remains in one outer partition. The \texttt{official\_all} inventory contains 306 recordings from 165 participants. Predictions are aggregated to equally weighted participants for primary OOF scoring, while recording-level fold means are retained to reproduce the published reporting convention.

\hypertarget{factorial-design-and-exact-information-flow}{%
\subsubsection{2.4.2 Factorial design and exact information flow}\label{factorial-design-and-exact-information-flow}}

We cross two LP-fitting scopes with two training-control scopes. \emph{Global} LP fits the reference once using all controls in the inventory. \emph{Local} LP fits normalisation parameters and LP coefficients using only controls in the permitted development partition. \emph{Test} training control uses the outer-test partition to monitor validation loss, select checkpoints, stop training, and adjust the learning rate. \emph{Inner} training control uses a participant-disjoint inner holdout drawn exclusively from the outer-training pool.

For outer fold \(k\), let \(T_{k}\) be the outer-training participants and \(E_{k}\) the outer-test participants. In a \texttt{test} arm, optimisation uses all of \(T_{k}\) and validation control uses \(E_{k}\). In an \texttt{inner} arm, \(T_{k}\) is split into a core-training set \(C_{k}\) and an inner-validation set \(V_{k}\), with \texttt{VAL\_FRAC=0.15}; optimisation uses \(C_{k}\) and training control uses \(V_{k}\). There is no final refit on \(C_{k} \cup V_{k}\). Consequently:

\begin{itemize}
\item
  under local LP, \texttt{local\_\_test} fits LP on all outer-training controls in \(T_{k}\), whereas \texttt{local\_\_inner} fits LP only on core-training controls in \(C_{k}\);
\item
  test-versus-inner contrasts change the training-control exposure, the amount of training data, and, under local LP, the reference-fit population;
\item
  the factorial estimates sensitivity to complete protocols, not a pure isolated causal effect of outer-test exposure.
\end{itemize}

\noindent\textbf{Tab. 5.} The original four LPGNet evaluation protocols. Core training uses approximately 85\% of the outer-training participants, without a final refit. Even local\_\_inner retains both cross-identifier duplicate pairs, including one with opposing labels; Section 2.1.1 identifies their partition crossings.

\begin{longtable}[]{@{}
  >{\raggedright\arraybackslash}p{(\columnwidth - 6\tabcolsep) * \real{0.1601}}
  >{\raggedright\arraybackslash}p{(\columnwidth - 6\tabcolsep) * \real{0.2201}}
  >{\raggedright\arraybackslash}p{(\columnwidth - 6\tabcolsep) * \real{0.2699}}
  >{\raggedright\arraybackslash}p{(\columnwidth - 6\tabcolsep) * \real{0.3499}}@{}}
% (duplicate of Tab. paragraph) \caption{The original four LPGNet evaluation protocols. Core training uses approximately 85\% of the outer-training participants, without a final refit. Even local\_\_inner retains both cross-identifier duplicate pairs, including one with opposing labels; Section 2.1.1 identifies their partition crossings.}\tabularnewline
\toprule
\begin{minipage}[b]{\linewidth}\raggedright
\textbf{Condition}
\end{minipage} & \begin{minipage}[b]{\linewidth}\raggedright
\textbf{LP-reference data}
\end{minipage} & \begin{minipage}[b]{\linewidth}\raggedright
\textbf{Optimisation / training control}
\end{minipage} & \begin{minipage}[b]{\linewidth}\raggedright
\textbf{Validity for primary evaluation}
\end{minipage} \\
\midrule
\endfirsthead
\toprule
\begin{minipage}[b]{\linewidth}\raggedright
\textbf{Condition}
\end{minipage} & \begin{minipage}[b]{\linewidth}\raggedright
\textbf{LP-reference data}
\end{minipage} & \begin{minipage}[b]{\linewidth}\raggedright
\textbf{Optimisation / training control}
\end{minipage} & \begin{minipage}[b]{\linewidth}\raggedright
\textbf{Validity for primary evaluation}
\end{minipage} \\
\midrule
\endhead
\texttt{global\_\_test} & All dataset controls & All \(T_{k}\) / outer test \(E_{k}\) & Invalid: global LP and outer-test control \\
\texttt{local\_\_test} & Controls in \(T_{k}\) & All \(T_{k}\) / outer test \(E_{k}\) & Invalid: outer-test control \\
\texttt{global\_\_inner} & All dataset controls & Core \(C_{k}\) / inner \(V_{k}\) & Invalid: global LP includes outer-test controls \\
\texttt{local\_\_inner} & Controls in \(C_{k}\) & Core \(C_{k}\) / inner \(V_{k}\) & Two tested mechanisms corrected; not identity-clean \\
\bottomrule
\end{longtable}

All conditions use the same participant-disjoint outer folds, architecture, window construction, and two-stage epoch budgets. The active seed configuration is

\texttt{SEED=1,~FOLD\_SEED=0}.

Outer folds use \texttt{FOLD\_SEED=0}. For fold \(k = 0,\ldots,9\), the value \(\mathtt{SEED +}k = 1 + k\) is used both for the participant-disjoint inner split (a 15\% holdout) and for training initialisation and shuffling, giving seeds 1--10. No candidate search or separate split seed enters this fixed-architecture factorial runner. The ten fold-specific values constitute one deterministic seed schedule, not ten repeated independent experiments, and do not estimate seed variability. Changing the seed or refit rule would change the protocol being compared.

A matched comparison would instead train both models on the same core participants, fit one LP reference to the same core controls and share the initial weights and training order. Only the validation partition driving checkpoint selection, early stopping and learning-rate scheduling in the two stages would change. The outer-test-controlled arm would be an audit, not a performance benchmark. The four completed arms do not provide this contrast.

\hypertarget{direct-model-benchmarks}{%
\subsection{2.5 Direct Model Benchmarks}\label{direct-model-benchmarks}}

\hypertarget{rationale-and-participant-independent-development}{%
\subsubsection{2.5.1 Rationale and participant-independent development}\label{rationale-and-participant-independent-development}}

Direct classifiers provide a contrast to residual preprocessing: they learn from VGRF windows without fitting an LP reference population. We compare a residual CNN and a Mamba sequence model {[}21{]} under the same curated inventory, outer folds, inner development partitions, candidate budget, and seed schedule. The purpose is not to exhaust all possible CNN or state-space architectures, but to provide reproducible direct-model reference points under participant-independent development.

The CNN reference has width 32 and four residual blocks, each containing two kernel-7 convolutions with dilations \(1,2,4,8\), channel layer normalisation, mean/std pooling, and dropout 0.2. The Mamba reference has width 64, two blocks, state width 16, convolution width 16, expansion factor 2, mean/std pooling, and dropout 0.2. Candidate parameter counts span 42,530--166,978 for CNN and 21,282--242,818 for Mamba. Eight prespecified candidates per family, including these references, are reported in Appendix~B.

The common eligibility rule requires at least 2,000 samples at 100~Hz. Nonoverlapping windows contain 500, 1,000, or 2,000 samples (5, 10, or 20 seconds), according to the selected candidate. Ten stratified outer participant folds are generated once with split seed 42 and shared by both families and all seeds. Within each outer-training set, a stratified 20\% participant holdout (approximately 29 people) governs learning-rate scheduling, early stopping, checkpoint selection, and candidate selection. The selection statistic is pooled inner participant log loss. Every candidate in a task sees the same inner split; outer-test recordings and labels are never supplied to these operations. The selected checkpoint is evaluated once on the outer fold without refitting on the combined core-training and inner participants.

Training uses batch size 32, at most 60 epochs, early-stopping patience 10, and a learning-rate reduction factor 0.5 after four stagnant epochs. Class weights are computed from core-training window counts only. Training-statistic normalisation is fitted within the core-training partition. Recording normalisation uses each recording's own channel means and standard deviations, without labels or other participants. Candidate generation uses search seed 90210; training seeds 42, 123, and 2026 change initialisation and shuffling but not participant folds. The complete design comprises 60 outer family--fold--seed tasks and 480 candidate fits.

\hypertarget{results}{%
\section{3 Results}\label{results}}

\hypertarget{deterministic-partition-replay}{%
\subsection{3.1 Deterministic partition replay}\label{deterministic-partition-replay}}

\noindent\textbf{Tab. 6.} Metadata-only replays of released fold constructions using audit seed 42 and fold zero. Overlap counts are distinct study-qualified participant IDs shared by training and validation. Grouped overlap is zero by construction. These are audit partitions, not reconstructed published folds.

\begin{longtable}[]{@{}
  >{\raggedright\arraybackslash}p{(\columnwidth - 8\tabcolsep) * \real{0.3999}}
  >{\raggedright\arraybackslash}p{(\columnwidth - 8\tabcolsep) * \real{0.1000}}
  >{\raggedright\arraybackslash}p{(\columnwidth - 8\tabcolsep) * \real{0.1201}}
  >{\raggedright\arraybackslash}p{(\columnwidth - 8\tabcolsep) * \real{0.1400}}
  >{\raggedright\arraybackslash}p{(\columnwidth - 8\tabcolsep) * \real{0.2400}}@{}}
% (duplicate of Tab. paragraph) \caption{Metadata-only replays of released fold constructions using audit seed 42 and fold zero. Overlap counts are distinct study-qualified participant IDs shared by training and validation. Grouped overlap is zero by construction. These are audit partitions, not reconstructed published folds.}\tabularnewline
\toprule
\begin{minipage}[b]{\linewidth}\raggedright
\textbf{Audited branch/subset}
\end{minipage} & \begin{minipage}[b]{\linewidth}\raggedright
\textbf{Files}
\end{minipage} & \begin{minipage}[b]{\linewidth}\raggedright
\textbf{Held out}
\end{minipage} & \begin{minipage}[b]{\linewidth}\raggedright
\textbf{ID overlap}
\end{minipage} & \begin{minipage}[b]{\linewidth}\raggedright
\textbf{Grouped overlap}
\end{minipage} \\
\midrule
\endfirsthead
\toprule
\begin{minipage}[b]{\linewidth}\raggedright
\textbf{Audited branch/subset}
\end{minipage} & \begin{minipage}[b]{\linewidth}\raggedright
\textbf{Files}
\end{minipage} & \begin{minipage}[b]{\linewidth}\raggedright
\textbf{Held out}
\end{minipage} & \begin{minipage}[b]{\linewidth}\raggedright
\textbf{ID overlap}
\end{minipage} & \begin{minipage}[b]{\linewidth}\raggedright
\textbf{Grouped overlap}
\end{minipage} \\
\midrule
\endhead
El Maachi et al. {[}10{]}: all controls & 92 & 9 & 4 & 0 \\
Naimi et al. {[}13{]}: \texttt{Ga} controls & 38 & 3 & 3 & 0 \\
Nguyen et al. {[}12{]}: all controls & 92 & 9 & 4 & 0 \\
Naimi et al. {[}14{]}: all controls & 92 & 9 & 4 & 0 \\
Naimi et al. {[}15{]}: \texttt{Ga} controls & 38 & 3 & 3 & 0 \\
Zhang et al. {[}19{]}: all controls & 92 & 9 & 4 & 0 \\
Li et al. {[}22{]}: all recordings & 306 & 62 & 29 & 0 \\
\bottomrule
\end{longtable}

Table 6 provides deterministic counterexamples for the specified inputs, audit seed, and fold arithmetic, not estimates of the prevalence of leakage across publications. In the first replay, \texttt{GaCo02\_01} is held out while \texttt{GaCo02\_02} remains in training. In the second, \texttt{GaCo06\_02} is held out while \texttt{GaCo06\_01} remains in training. In the SubGaitNet audit fold, 29 participant IDs occur on both sides. Participant grouping eliminates these overlaps by construction. The repeated counts across several control branches follow from shared file subsets, shuffle conventions, and fold arithmetic; they are not independent splitting protocols.

These findings establish that specific released recording-based constructors do not enforce participant independence when repeated recordings are supplied. They do not establish the exact inputs or folds that produced the original publications' scores, measure their accuracy after correction, or show that their models learned only identity. A curated input subset could contain one recording per participant. The conclusion is therefore a conditional implementation finding for repeated-recording inputs, not a blanket invalidation of the associated publications.

\hypertarget{source-level-findings-without-numerical-overlap-reconstruction}{%
\subsection{3.2 Source-level findings without numerical overlap reconstruction}\label{source-level-findings-without-numerical-overlap-reconstruction}}

Table 7 is the broader source-level audit. The first five entries also appear in Table 6, where their input inventories permit numerical replay. For the remaining five, source inspection establishes an ungrouped row- or segment-level operation, but unavailable training recordings, precomputed arrays, or row-to-participant mappings prevent an exact fold reconstruction and overlap count. No numerical overlap is inferred where provenance is incomplete.

\noindent\textbf{Tab. 7.} Additional released implementations whose inspected split paths do not group by participant ID. The first five studies operate directly on recording files. For the remaining five, incomplete row or segment provenance precludes participant-overlap counts and exact published-fold reconstruction.

\begin{longtable}[]{@{}
  >{\raggedright\arraybackslash}p{(\columnwidth - 6\tabcolsep) * \real{0.2200}}
  >{\raggedright\arraybackslash}p{(\columnwidth - 6\tabcolsep) * \real{0.1501}}
  >{\raggedright\arraybackslash}p{(\columnwidth - 6\tabcolsep) * \real{0.3799}}
  >{\raggedright\arraybackslash}p{(\columnwidth - 6\tabcolsep) * \real{0.2501}}@{}}
% (duplicate of Tab. paragraph) \caption{Additional released implementations whose inspected split paths do not group by participant ID. The first five studies operate directly on recording files. For the remaining five, incomplete row or segment provenance precludes participant-overlap counts and exact published-fold reconstruction.}\tabularnewline
\toprule
\begin{minipage}[b]{\linewidth}\raggedright
\textbf{Study}
\end{minipage} & \begin{minipage}[b]{\linewidth}\raggedright
\textbf{Split unit}
\end{minipage} & \begin{minipage}[b]{\linewidth}\raggedright
\textbf{Released operation}
\end{minipage} & \begin{minipage}[b]{\linewidth}\raggedright
\textbf{Reconstruction limit}
\end{minipage} \\
\midrule
\endfirsthead
\toprule
\begin{minipage}[b]{\linewidth}\raggedright
\textbf{Study}
\end{minipage} & \begin{minipage}[b]{\linewidth}\raggedright
\textbf{Split unit}
\end{minipage} & \begin{minipage}[b]{\linewidth}\raggedright
\textbf{Released operation}
\end{minipage} & \begin{minipage}[b]{\linewidth}\raggedright
\textbf{Reconstruction limit}
\end{minipage} \\
\midrule
\endhead
Nguyen et al. {[}12{]} & Recording paths & Shuffled per-file boundaries followed by ungrouped fold slices & Published folds not reconstructed \\
Naimi et al. {[}14{]} & Recording paths & Shuffled per-file boundaries followed by ungrouped fold slices & Published folds not reconstructed \\
Naimi et al. {[}15{]} & Recording paths & Shuffled per-file boundaries followed by ungrouped fold slices & Published folds not reconstructed \\
Zhang et al. {[}19{]} & Recording paths & Adapted Nguyen per-file boundary and fold path & Shared implementation lineage \\
Li et al. {[}22{]} & Recording paths & Shuffled \texttt{KFold} over the recording-file list & Protocol--code consistency finding \\
Vimalajeewa et al. {[}23{]} & Feature rows & Class-wise \texttt{randperm} without groups & Row-to-participant map unavailable \\
Nguyen et al. {[}24{]} & Gait segments & \texttt{random\_split} and ordinary \texttt{StratifiedKFold} & Training recordings not released \\
Zhao et al. {[}25{]} & Array rows & \texttt{train\_test\_split} without groups & Precomputed gait arrays unavailable \\
Mittra and Rustagi {[}9{]} & Transformed rows & \texttt{train\_test\_split} without groups & Row-to-participant provenance incomplete \\
Zhao et al. {[}26{]} & Array rows & Paired \texttt{train\_test\_split} calls without groups & Local precomputed arrays unavailable \\
\bottomrule
\end{longtable}

The Nguyen, HCT, InceptoFormer, and Zhang entries share implementation lineage; Zhang's gait code is adapted from Nguyen's release. They should not be counted as independent validation protocols. More generally, the source findings do not establish that any audited model memorised participant identity. They establish where participant grouping is absent and where a complete reconstruction is or is not possible.

\hypertarget{controlled-partition-sensitivity-with-a-fixed-lstm}{%
\subsection{3.3 Controlled partition sensitivity with a fixed LSTM}\label{controlled-partition-sensitivity-with-a-fixed-lstm}}

Under recording-level partitioning, validation selected the checkpoint at epoch 47. That partition informed checkpoint selection as well as sharing participants with training. The recording-level arm reached 92.50\% accuracy; accuracy and macro-F1 differed between arms by 9.42 and 9.45 percentage points, respectively (Table 8). Figure 2 shows the optimisation history.

The same small LSTM scored about 9.4 points lower when the partition unit changed from recording to participant. Because this change also altered the evaluation cohort, the result demonstrates sensitivity to the partition policy rather than the isolated effect of participant overlap. Section 3.5 examines a related question on shared outer folds: how performance varies across complete LPGNet protocols.

\noindent\textbf{Tab. 8.} Performance of the same 64-hidden-unit LSTM under recording-level and participant-disjoint splits. All scores are percentages.

\begin{longtable}[]{@{}
  >{\raggedright\arraybackslash}p{(\columnwidth - 4\tabcolsep) * \real{0.3400}}
  >{\raggedright\arraybackslash}p{(\columnwidth - 4\tabcolsep) * \real{0.3300}}
  >{\raggedright\arraybackslash}p{(\columnwidth - 4\tabcolsep) * \real{0.3300}}@{}}
% (duplicate of Tab. paragraph) \caption{Performance of the same 64-hidden-unit LSTM under recording-level and participant-disjoint splits. All scores are percentages.}\tabularnewline
\toprule
\begin{minipage}[b]{\linewidth}\raggedright
\textbf{Metric}
\end{minipage} & \begin{minipage}[b]{\linewidth}\raggedright
\textbf{Recording-level split}
\end{minipage} & \begin{minipage}[b]{\linewidth}\raggedright
\textbf{Participant-disjoint split}
\end{minipage} \\
\midrule
\endfirsthead
\toprule
\begin{minipage}[b]{\linewidth}\raggedright
\textbf{Metric}
\end{minipage} & \begin{minipage}[b]{\linewidth}\raggedright
\textbf{Recording-level split}
\end{minipage} & \begin{minipage}[b]{\linewidth}\raggedright
\textbf{Participant-disjoint split}
\end{minipage} \\
\midrule
\endhead
Accuracy & 92.50 & 83.08 \\
Macro precision & 92.62 & 83.35 \\
Macro recall & 92.83 & 83.10 \\
Macro F1 & 92.50 & 83.05 \\
Control F1 & 92.31 & 83.74 \\
PD F1 & 92.68 & 82.35 \\
\bottomrule
\end{longtable}

\includegraphics{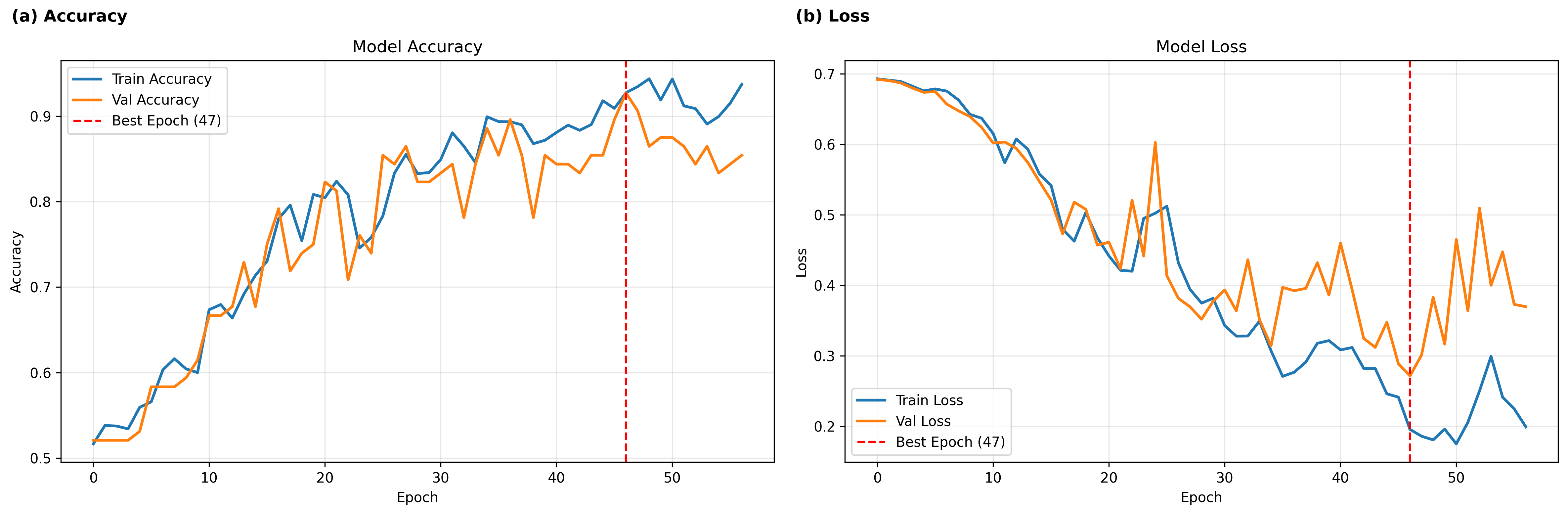}

\noindent\textbf{Fig. 2.} Training and validation curves for the 64-hidden-unit LSTM under the recording-level arm. The red dashed line marks the checkpoint selected from that arm's validation trajectory (epoch 47).

\hypertarget{published-style-lpgnet-reconstruction}{%
\subsection{3.4 Published-style LPGNet reconstruction}\label{published-style-lpgnet-reconstruction}}

The released protocol corresponds to \texttt{global\_\_test}: LP coefficients are fitted once from all control recordings, and the outer-test partition controls early stopping and learning-rate scheduling. Under this condition, our recording-level fold means closely reconstruct the published values (Table 9). This establishes that published-style numbers are attainable under the released implementation and inventory. It does not establish every original fold, random state, or execution detail, and it does not convert the released protocol into an unbiased evaluation.

\noindent\textbf{Tab. 9.} Published LPGNet results and our reconstruction under the released \texttt{global\_\_test} protocol. Values are means and standard deviations of recording-level metrics across ten outer folds. These are not pooled participant-level estimates and are not presented as valid unseen-participant performance.

\begin{longtable}[]{@{}
  >{\raggedright\arraybackslash}p{(\columnwidth - 6\tabcolsep) * \real{0.2201}}
  >{\raggedright\arraybackslash}p{(\columnwidth - 6\tabcolsep) * \real{0.2600}}
  >{\raggedright\arraybackslash}p{(\columnwidth - 6\tabcolsep) * \real{0.2799}}
  >{\raggedright\arraybackslash}p{(\columnwidth - 6\tabcolsep) * \real{0.2400}}@{}}
% (duplicate of Tab. paragraph) \caption{Published LPGNet results and our reconstruction under the released global\_\_test protocol. Values are means and standard deviations of recording-level metrics across ten outer folds. These are not pooled participant-level estimates and are not presented as valid unseen-participant performance.}\tabularnewline
\toprule
\begin{minipage}[b]{\linewidth}\raggedright
\textbf{Metric}
\end{minipage} & \begin{minipage}[b]{\linewidth}\raggedright
\textbf{Published mean} \(\pm\) \textbf{SD}
\end{minipage} & \begin{minipage}[b]{\linewidth}\raggedright
\textbf{Reconstructed mean} \(\pm\) \textbf{SD}
\end{minipage} & \begin{minipage}[b]{\linewidth}\raggedright
\textbf{Mean difference}
\end{minipage} \\
\midrule
\endfirsthead
\toprule
\begin{minipage}[b]{\linewidth}\raggedright
\textbf{Metric}
\end{minipage} & \begin{minipage}[b]{\linewidth}\raggedright
\textbf{Published mean} \(\pm\) \textbf{SD}
\end{minipage} & \begin{minipage}[b]{\linewidth}\raggedright
\textbf{Reconstructed mean} \(\pm\) \textbf{SD}
\end{minipage} & \begin{minipage}[b]{\linewidth}\raggedright
\textbf{Mean difference}
\end{minipage} \\
\midrule
\endhead
Accuracy & \(0.903 \pm 0.058\) & \(0.9044 \pm 0.0425\) & \(+ 0.0014\) \\
PD F1 & \(0.932 \pm 0.036\) & \(0.9337 \pm 0.0265\) & \(+ 0.0017\) \\
ROC AUC & \(0.917 \pm 0.094\) & \(0.9083 \pm 0.1061\) & \(- 0.0087\) \\
\bottomrule
\end{longtable}

The close agreement between the published and reconstructed recording-level fold means supports the fidelity of the released-style reconstruction under the specified inventory and implementation. It does not validate the released evaluation protocol, nor does it imply equivalence between recording-level fold means and participant-level pooled OOF estimates.

Two information flows prevent a valid primary interpretation of this condition. First, global LP fitting uses outer-test controls to estimate the reference transformation applied to their own recordings. Because PD recordings do not enter the fit, this exposure is asymmetric. Second, outer-test predictions influence early stopping and learning-rate scheduling before the same partition is scored. The reconstruction is therefore retained for implementation fidelity and protocol analysis, not as a leakage-free benchmark.

\hypertarget{participant-level-factorial-results-and-uncertainty}{%
\subsection{3.5 Participant-level factorial results and uncertainty}\label{participant-level-factorial-results-and-uncertainty}}

Table 10 reports pooled participant-level OOF metrics. Each condition contains the same 165 participants. These values are not contradicted by the close published-style match in Table 9: the latter averages recording-level fold metrics, whereas the former computes metrics over equally weighted participants.

\noindent\textbf{Tab. 10.} Pooled participant-level OOF results for four LPGNet protocols. Accuracy, balanced accuracy, macro-F1, sensitivity and specificity are percentages. NLL is mean log loss. Counts are TN/FP/FN/TP at threshold 0.5.

\begin{longtable}[]{@{}
  >{\raggedright\arraybackslash}p{(\columnwidth - 18\tabcolsep) * \real{0.1731}}
  >{\raggedright\arraybackslash}p{(\columnwidth - 18\tabcolsep) * \real{0.0761}}
  >{\raggedright\arraybackslash}p{(\columnwidth - 18\tabcolsep) * \real{0.0882}}
  >{\raggedright\arraybackslash}p{(\columnwidth - 18\tabcolsep) * \real{0.0937}}
  >{\raggedright\arraybackslash}p{(\columnwidth - 18\tabcolsep) * \real{0.0728}}
  >{\raggedright\arraybackslash}p{(\columnwidth - 18\tabcolsep) * \real{0.0728}}
  >{\raggedright\arraybackslash}p{(\columnwidth - 18\tabcolsep) * \real{0.0860}}
  >{\raggedright\arraybackslash}p{(\columnwidth - 18\tabcolsep) * \real{0.0860}}
  >{\raggedright\arraybackslash}p{(\columnwidth - 18\tabcolsep) * \real{0.0860}}
  >{\raggedright\arraybackslash}p{(\columnwidth - 18\tabcolsep) * \real{0.1654}}@{}}
% (duplicate of Tab. paragraph) \caption{Pooled participant-level OOF results for four LPGNet protocols. Accuracy, balanced accuracy, macro-F1, sensitivity and specificity are percentages. NLL is mean log loss. Counts are TN/FP/FN/TP at threshold 0.5.}\tabularnewline
\toprule
\begin{minipage}[b]{\linewidth}\raggedright
\textbf{Condition}
\end{minipage} & \begin{minipage}[b]{\linewidth}\raggedright
\textbf{Acc.}
\end{minipage} & \begin{minipage}[b]{\linewidth}\raggedright
\textbf{Bal. acc.}
\end{minipage} & \begin{minipage}[b]{\linewidth}\raggedright
\textbf{Macro-F1}
\end{minipage} & \begin{minipage}[b]{\linewidth}\raggedright
\textbf{Sens.}
\end{minipage} & \begin{minipage}[b]{\linewidth}\raggedright
\textbf{Spec.}
\end{minipage} & \begin{minipage}[b]{\linewidth}\raggedright
\textbf{AUC}
\end{minipage} & \begin{minipage}[b]{\linewidth}\raggedright
\textbf{NLL}
\end{minipage} & \begin{minipage}[b]{\linewidth}\raggedright
\textbf{Brier}
\end{minipage} & \begin{minipage}[b]{\linewidth}\raggedright
\textbf{TN/FP/FN/TP}
\end{minipage} \\
\midrule
\endfirsthead
\toprule
\begin{minipage}[b]{\linewidth}\raggedright
\textbf{Condition}
\end{minipage} & \begin{minipage}[b]{\linewidth}\raggedright
\textbf{Acc.}
\end{minipage} & \begin{minipage}[b]{\linewidth}\raggedright
\textbf{Bal. acc.}
\end{minipage} & \begin{minipage}[b]{\linewidth}\raggedright
\textbf{Macro-F1}
\end{minipage} & \begin{minipage}[b]{\linewidth}\raggedright
\textbf{Sens.}
\end{minipage} & \begin{minipage}[b]{\linewidth}\raggedright
\textbf{Spec.}
\end{minipage} & \begin{minipage}[b]{\linewidth}\raggedright
\textbf{AUC}
\end{minipage} & \begin{minipage}[b]{\linewidth}\raggedright
\textbf{NLL}
\end{minipage} & \begin{minipage}[b]{\linewidth}\raggedright
\textbf{Brier}
\end{minipage} & \begin{minipage}[b]{\linewidth}\raggedright
\textbf{TN/FP/FN/TP}
\end{minipage} \\
\midrule
\endhead
\texttt{global\_\_test} & 86.06 & 84.97 & 85.52 & 93.55 & 76.39 & 0.9147 & 0.3803 & 0.1188 & 55/17/6/87 \\
\texttt{local\_\_test} & 84.24 & 82.89 & 83.50 & 93.55 & 72.22 & 0.9120 & 0.3845 & 0.1206 & 52/20/6/87 \\
\texttt{global\_\_inner} & 72.73 & 70.47 & 70.64 & 88.17 & 52.78 & 0.8154 & 0.5340 & 0.1772 & 38/34/11/82 \\
\texttt{local\_\_inner} & 70.91 & 68.23 & 68.10 & 89.25 & 47.22 & 0.8359 & 0.5285 & 0.1757 & 34/38/10/83 \\
\bottomrule
\end{longtable}

Across both LP-fitting scopes, the test-control protocols yielded 13.33 percentage points higher participant-level accuracy than their corresponding inner-control protocols. These are observed differences between complete training and evaluation protocols, not estimates of the effect of outer-test exposure alone. Inner-control conditions use a smaller core-training subset without a final refit, and \texttt{local\_\_inner} additionally estimates the LP reference from fewer controls. Specificity is 23.61 and 25.00 points higher in the respective test-control comparisons, and log loss is lower by 0.1537 and 0.1440. The observed differences are therefore expressed especially through control classification and probability quality, not merely through PD sensitivity.

\noindent\textbf{Tab. 11.} Paired participant-bootstrap contrasts for the LPGNet factorial experiment. Accuracy differences are percentage points; intervals are 95\% percentile intervals from 1,000 class-stratified participant resamples with seed 2028. Intervals are conditional on fitted OOF predictions and do not include refitting or seed variability.

\begin{longtable}[]{@{}
  >{\raggedright\arraybackslash}p{(\columnwidth - 4\tabcolsep) * \real{0.4001}}
  >{\raggedright\arraybackslash}p{(\columnwidth - 4\tabcolsep) * \real{0.3000}}
  >{\raggedright\arraybackslash}p{(\columnwidth - 4\tabcolsep) * \real{0.2999}}@{}}
% (duplicate of Tab. paragraph) \caption{Paired participant-bootstrap contrasts for the LPGNet factorial experiment. Accuracy differences are percentage points; intervals are 95\% percentile intervals from 1,000 class-stratified participant resamples with seed 2028. Intervals are conditional on fitted OOF predictions and do not include refitting or seed variability.}\tabularnewline
\toprule
\begin{minipage}[b]{\linewidth}\raggedright
\textbf{Contrast}
\end{minipage} & \begin{minipage}[b]{\linewidth}\raggedright
\(\Delta\) \textbf{accuracy (95\% interval)}
\end{minipage} & \begin{minipage}[b]{\linewidth}\raggedright
\(\Delta\) \textbf{AUC (95\% interval)}
\end{minipage} \\
\midrule
\endfirsthead
\toprule
\begin{minipage}[b]{\linewidth}\raggedright
\textbf{Contrast}
\end{minipage} & \begin{minipage}[b]{\linewidth}\raggedright
\(\Delta\) \textbf{accuracy (95\% interval)}
\end{minipage} & \begin{minipage}[b]{\linewidth}\raggedright
\(\Delta\) \textbf{AUC (95\% interval)}
\end{minipage} \\
\midrule
\endhead
\texttt{global\_\_test} \(-\) \texttt{global\_\_inner} & +13.33 (8.47, 18.79) & +0.0993 (0.0602, 0.1473) \\
\texttt{local\_\_test} \(-\) \texttt{local\_\_inner} & +13.33 (7.88, 19.39) & +0.0762 (0.0402, 0.1193) \\
\texttt{global\_\_test} \(-\) \texttt{local\_\_test} & +1.82 (\(-\)1.21, 5.45) & +0.0027 (\(-\)0.0094, 0.0152) \\
\texttt{global\_\_inner} \(-\) \texttt{local\_\_inner} & +1.82 (\(-\)1.82, 5.45) & \(-\)0.0205 (\(-\)0.0433, 0.0002) \\
\texttt{global\_\_test} \(-\) \texttt{local\_\_inner} & +15.15 (10.30, 20.61) & +0.0789 (0.0412, 0.1186) \\
\bottomrule
\end{longtable}

The observed global-versus-local accuracy difference was 1.82 percentage points under both training-control conditions, with paired participant-bootstrap intervals including zero (Table 11). This result indicates a comparatively small and uncertain accuracy difference in this reconstruction; it does not establish a statistically reliable accuracy advantage for either LP-fitting scope. The corresponding AUC contrasts also have intervals including zero. These results do not make global preprocessing methodologically acceptable: estimating a reference transformation from outer-test controls violates preprocessing independence regardless of whether the measured performance difference is large.

The identical 13.33-point accuracy gaps do not rule out an interaction between LP scope and training control. Both estimates use one set of folds and one seed schedule; no interval for their difference was estimated.

Under the \texttt{local\_\_inner} protocol, participant-bootstrap 95\% intervals are 64.85--77.58\% for accuracy, 82.80--94.62\% for sensitivity, 36.11--58.33\% for specificity, and 0.7701--0.8973 for ROC AUC. The model retains substantial PD sensitivity and ranking information, but its fixed-threshold control classification is weak: 38 of 72 controls are false positives, compared with ten false negatives among 93 PD participants. The comparatively high AUC alongside low specificity illustrates why ranking and operating-point performance should be reported separately. No threshold was tuned on OOF predictions.

\includegraphics{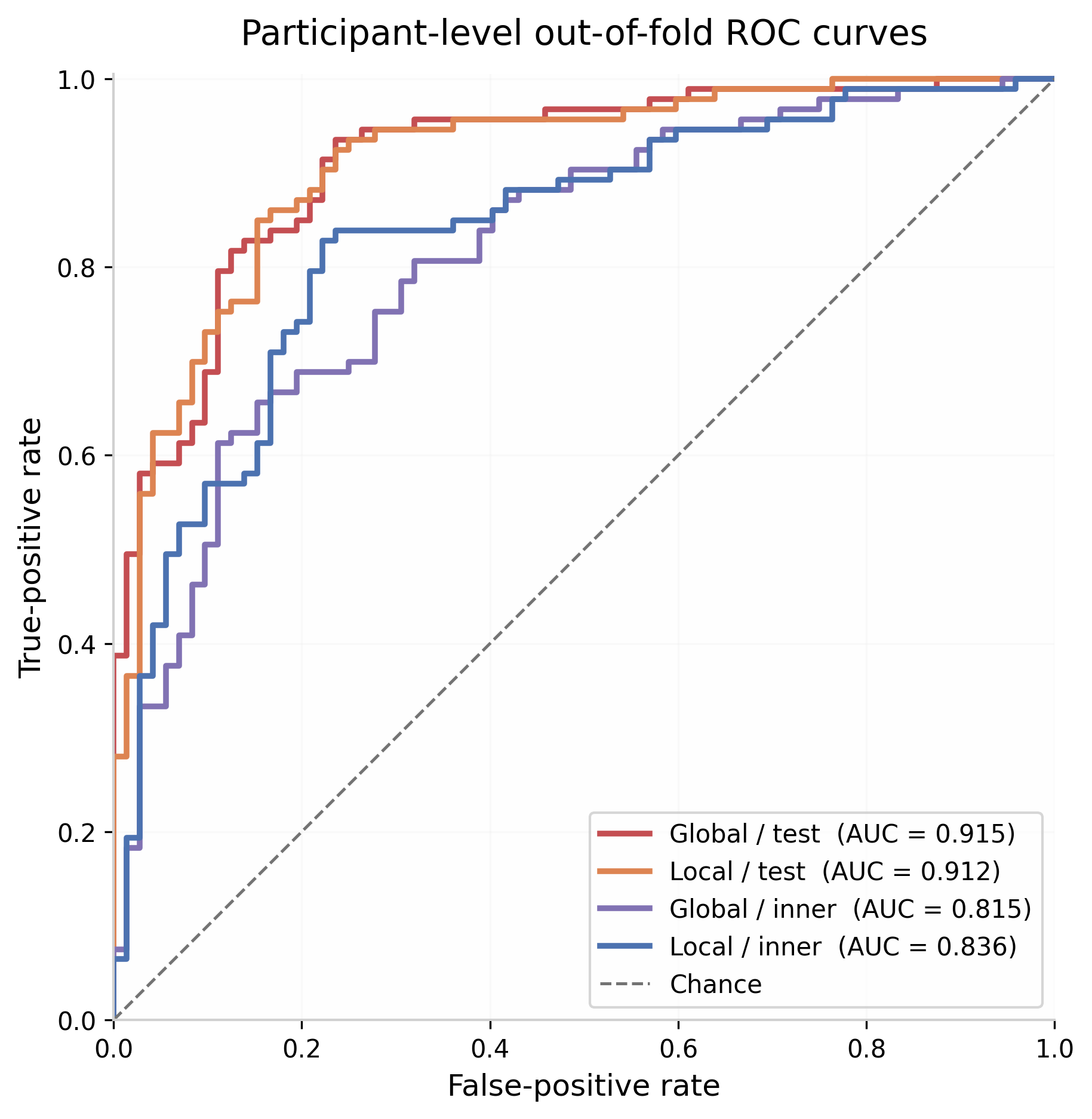}

\noindent\textbf{Fig. 3.} Participant-level pooled OOF ROC curves for all four LPGNet conditions. AUC values are calculated after averaging recording probabilities within each participant. Curves are conditional on the single factorial seed schedule.

\includegraphics{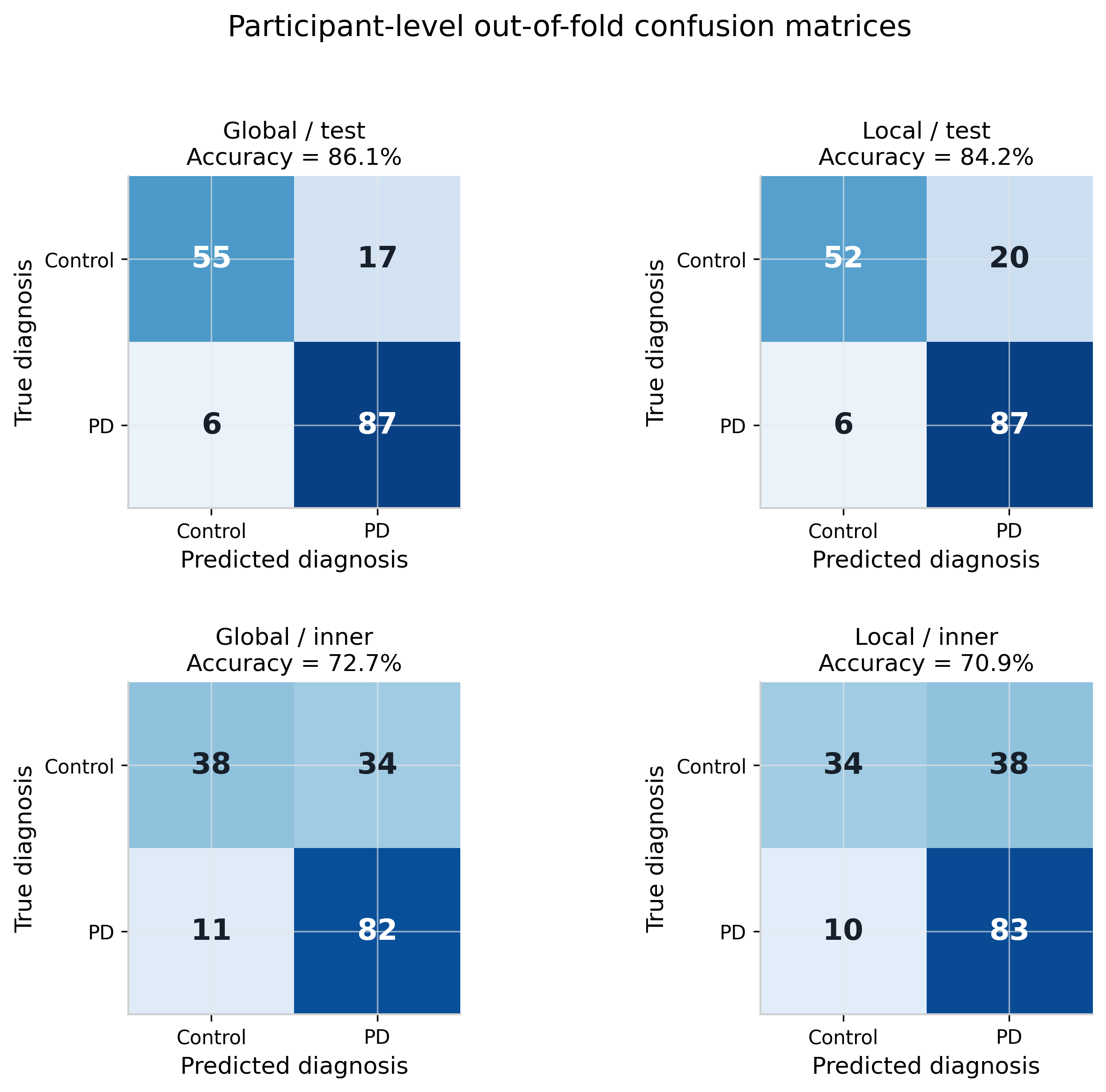}

\noindent\textbf{Fig. 4.} Participant-level pooled OOF confusion matrices at threshold 0.5. Rows are true diagnoses and columns are predicted diagnoses. The \texttt{local\_\_inner} protocol preserves high PD sensitivity but produces substantially more control false positives than \texttt{global\_\_test}.

Moving from \texttt{global\_\_test} to \texttt{local\_\_inner} increases control false positives from 17 to 38 and PD false negatives from six to ten (Figures 3 and 4). Participant accuracy falls even though \texttt{local\_\_inner} has higher AUC than \texttt{global\_\_inner}. This pattern cautions against interpreting any single thresholded metric as a complete assessment of representation quality. Recording-stage optimisation histories are provided in Appendix~C; for \texttt{test} conditions, their validation curves are outer-test training-control traces, not independent generalisation curves.

\hypertarget{error-analysis-under-local__inner}{%
\subsection{\texorpdfstring{3.6 Error analysis under \texttt{local\_\_inner}}{3.6 Error analysis under local\_\_inner}}\label{error-analysis-under-local__inner}}

Under \texttt{local\_\_inner}, PD sensitivity is 81.82\% at HY~2 (45/55), 100\% at HY~2.5 (28/28), and 100\% at HY~3 (10/10). These are binary-detection sensitivities, not severity-classification accuracies, and the advanced-stage denominators are small. Study-stratified results also differ. Control correctness is 33.33\% in Ga (6/18), 48.00\% in Ju (12/25), and 55.17\% in Si (16/29). PD sensitivity is 93.10\% in Ga (27/29), 96.55\% in Ju (28/29), and 80.00\% in Si (28/35). Fold accuracy ranges from 56.25\% to 87.50\%. These subgroup and fold differences are descriptive; they do not identify causal study effects and are not independent replications.

The \texttt{local\_\_inner} protocol is the most conservative protocol considered, but only with respect to the two tested mechanisms. Its inventory and no-refit qualifications are defined in Sections~2.1 and 2.4.2. The error analysis is therefore descriptive: high PD sensitivity coexists with weak control correctness, and neither subgroup differences nor fold differences constitute independent replication.

\hypertarget{participant-level-results}{%
\subsection{3.7 Participant-level results}\label{participant-level-results}}

\noindent\textbf{Tab. 12.} Direct-model participant-level OOF results. Values are means across training seeds 42, 123, and 2026. Accuracy, balanced accuracy, sensitivity, specificity, and macro-F1 are percentages. Full seed-specific results appear in Appendix~B. These results use the curated 161-participant cohort and are not directly comparable to the LPGNet factorial numbers.

\begin{longtable}[]{@{}
  >{\raggedright\arraybackslash}p{(\columnwidth - 14\tabcolsep) * \real{0.1200}}
  >{\raggedright\arraybackslash}p{(\columnwidth - 14\tabcolsep) * \real{0.1200}}
  >{\raggedright\arraybackslash}p{(\columnwidth - 14\tabcolsep) * \real{0.1400}}
  >{\raggedright\arraybackslash}p{(\columnwidth - 14\tabcolsep) * \real{0.1201}}
  >{\raggedright\arraybackslash}p{(\columnwidth - 14\tabcolsep) * \real{0.1300}}
  >{\raggedright\arraybackslash}p{(\columnwidth - 14\tabcolsep) * \real{0.1300}}
  >{\raggedright\arraybackslash}p{(\columnwidth - 14\tabcolsep) * \real{0.1100}}
  >{\raggedright\arraybackslash}p{(\columnwidth - 14\tabcolsep) * \real{0.1300}}@{}}
% (duplicate of Tab. paragraph) \caption{Direct-model participant-level OOF results. Values are means across training seeds 42, 123, and 2026. Accuracy, balanced accuracy, sensitivity, specificity, and macro-F1 are percentages. Full seed-specific results appear in Supplementary Appendix~B. These results use the curated 161-participant cohort and are not directly comparable to the LPGNet factorial numbers.}\tabularnewline
\toprule
\begin{minipage}[b]{\linewidth}\raggedright
\textbf{Model}
\end{minipage} & \begin{minipage}[b]{\linewidth}\raggedright
\textbf{Accuracy}
\end{minipage} & \begin{minipage}[b]{\linewidth}\raggedright
\textbf{Balanced acc.}
\end{minipage} & \begin{minipage}[b]{\linewidth}\raggedright
\textbf{Macro-F1}
\end{minipage} & \begin{minipage}[b]{\linewidth}\raggedright
\textbf{Sensitivity}
\end{minipage} & \begin{minipage}[b]{\linewidth}\raggedright
\textbf{Specificity}
\end{minipage} & \begin{minipage}[b]{\linewidth}\raggedright
\textbf{AUC}
\end{minipage} & \begin{minipage}[b]{\linewidth}\raggedright
\textbf{Log loss}
\end{minipage} \\
\midrule
\endfirsthead
\toprule
\begin{minipage}[b]{\linewidth}\raggedright
\textbf{Model}
\end{minipage} & \begin{minipage}[b]{\linewidth}\raggedright
\textbf{Accuracy}
\end{minipage} & \begin{minipage}[b]{\linewidth}\raggedright
\textbf{Balanced acc.}
\end{minipage} & \begin{minipage}[b]{\linewidth}\raggedright
\textbf{Macro-F1}
\end{minipage} & \begin{minipage}[b]{\linewidth}\raggedright
\textbf{Sensitivity}
\end{minipage} & \begin{minipage}[b]{\linewidth}\raggedright
\textbf{Specificity}
\end{minipage} & \begin{minipage}[b]{\linewidth}\raggedright
\textbf{AUC}
\end{minipage} & \begin{minipage}[b]{\linewidth}\raggedright
\textbf{Log loss}
\end{minipage} \\
\midrule
\endhead
CNN & 75.98 & 75.79 & 75.71 & 77.41 & 74.18 & 0.824 & 0.560 \\
Mamba & 73.50 & 73.47 & 73.28 & 73.70 & 73.24 & 0.820 & 0.552 \\
\bottomrule
\end{longtable}

Table 12 shows reproducible but imperfect ranking information in normalised VGRF. The central comparison is the similarity of ranking performance: seed-mean AUC is 0.824 for CNN and 0.820 for Mamba, and the paired AUC difference changes sign across seeds. Seed-mean accuracy is 75.98\% for CNN and 73.50\% for Mamba, whereas mean log loss is slightly lower for Mamba (0.552 versus 0.560). These descriptive seed summaries do not establish a clear architectural advantage for either family; in particular, the accuracy difference does not justify a conclusion of definitive CNN superiority.

At the fixed threshold, 23--28\% of participants are misclassified depending on model and seed. Model selection also varies across tasks: the most frequently selected CNN is \texttt{cnn\_06} (9/30 tasks), and the most frequent Mamba is \texttt{mamba\_07} (8/30). Median selected epochs are 7.5 for CNN and 14 for Mamba. No candidate dominates across folds and seeds. Secondary window-level results and full candidate configurations appear in Appendix~B; window totals vary with selected context and must not be treated as independent replications.

The direct results should not be placed in an unqualified numerical ranking with the \texttt{local\_\_inner} protocol. The direct benchmark uses 292 recordings from 161 participants, split seed 42, an inner 20\% holdout, candidate selection by inner participant log loss, and three training seeds. The factorial study uses 306 recordings from 165 participants, fold seed 0, a 15\% inner holdout, no final refit, and one seed schedule. Signal preprocessing and model-selection rules also differ. These experiments answer complementary questions about evaluation validity, not a matched question about which architecture is best.

\hypertarget{severity--and-study-stratified-errors}{%
\subsection{3.8 Severity- and study-stratified errors}\label{severity--and-study-stratified-errors}}

\noindent\textbf{Tab. 13.} Exploratory participant-level PD sensitivity by verified HY stage. Values are seed-mean percentages with the minimum--maximum across seeds in parentheses. This is binary PD-detection sensitivity, not severity classification accuracy. Controls are not HY~0.

\begin{longtable}[]{@{}
  >{\raggedright\arraybackslash}p{(\columnwidth - 6\tabcolsep) * \real{0.1800}}
  >{\raggedright\arraybackslash}p{(\columnwidth - 6\tabcolsep) * \real{0.2000}}
  >{\raggedright\arraybackslash}p{(\columnwidth - 6\tabcolsep) * \real{0.3099}}
  >{\raggedright\arraybackslash}p{(\columnwidth - 6\tabcolsep) * \real{0.3100}}@{}}
% (duplicate of Tab. paragraph) \caption{Exploratory participant-level PD sensitivity by verified HY stage. Values are seed-mean percentages with the minimum--maximum across seeds in parentheses. This is binary PD-detection sensitivity, not severity classification accuracy. Controls are not HY~0.}\tabularnewline
\toprule
\begin{minipage}[b]{\linewidth}\raggedright
\textbf{HY stage}
\end{minipage} & \begin{minipage}[b]{\linewidth}\raggedright
\textbf{PD participants}
\end{minipage} & \begin{minipage}[b]{\linewidth}\raggedright
\textbf{CNN sensitivity}
\end{minipage} & \begin{minipage}[b]{\linewidth}\raggedright
\textbf{Mamba sensitivity}
\end{minipage} \\
\midrule
\endfirsthead
\toprule
\begin{minipage}[b]{\linewidth}\raggedright
\textbf{HY stage}
\end{minipage} & \begin{minipage}[b]{\linewidth}\raggedright
\textbf{PD participants}
\end{minipage} & \begin{minipage}[b]{\linewidth}\raggedright
\textbf{CNN sensitivity}
\end{minipage} & \begin{minipage}[b]{\linewidth}\raggedright
\textbf{Mamba sensitivity}
\end{minipage} \\
\midrule
\endhead
2.0 & 53 & 69.8 (67.9--71.7) & 64.2 (58.5--67.9) \\
2.5 & 28 & 84.5 (82.1--85.7) & 83.3 (82.1--85.7) \\
3.0 & 9 & 100.0 (100.0--100.0) & 100.0 (100.0--100.0) \\
\bottomrule
\end{longtable}

HY~2 accounted for most persistent PD false negatives (Table 13). Mean predicted PD probabilities also increase with stage: 0.650, 0.786, and 0.891 for CNN at HY~2, 2.5, and 3, and 0.622, 0.779, and 0.886 for Mamba. Both families detected all nine HY~3 participants in every seed, but repeated seeds do not increase that small clinical denominator. The overall pattern is consistent with more advanced disease producing a more readily detectable force phenotype; given the nine-person HY~3 subgroup and observational design, it remains exploratory rather than a confirmatory severity finding.

\noindent\textbf{Tab. 14.} Exploratory seed-mean correctness by study and diagnosis. For controls this is subgroup specificity; for PD it is subgroup sensitivity.

\begin{longtable}[]{@{}
  >{\raggedright\arraybackslash}p{(\columnwidth - 8\tabcolsep) * \real{0.1201}}
  >{\raggedright\arraybackslash}p{(\columnwidth - 8\tabcolsep) * \real{0.1800}}
  >{\raggedright\arraybackslash}p{(\columnwidth - 8\tabcolsep) * \real{0.1800}}
  >{\raggedright\arraybackslash}p{(\columnwidth - 8\tabcolsep) * \real{0.2600}}
  >{\raggedright\arraybackslash}p{(\columnwidth - 8\tabcolsep) * \real{0.2599}}@{}}
% (duplicate of Tab. paragraph) \caption{Exploratory seed-mean correctness by study and diagnosis. For controls this is subgroup specificity; for PD it is subgroup sensitivity.}\tabularnewline
\toprule
\begin{minipage}[b]{\linewidth}\raggedright
\textbf{Study}
\end{minipage} & \begin{minipage}[b]{\linewidth}\raggedright
\textbf{Diagnosis}
\end{minipage} & \begin{minipage}[b]{\linewidth}\raggedright
\textbf{Participants}
\end{minipage} & \begin{minipage}[b]{\linewidth}\raggedright
\textbf{CNN (\%)}
\end{minipage} & \begin{minipage}[b]{\linewidth}\raggedright
\textbf{Mamba (\%)}
\end{minipage} \\
\midrule
\endfirsthead
\toprule
\begin{minipage}[b]{\linewidth}\raggedright
\textbf{Study}
\end{minipage} & \begin{minipage}[b]{\linewidth}\raggedright
\textbf{Diagnosis}
\end{minipage} & \begin{minipage}[b]{\linewidth}\raggedright
\textbf{Participants}
\end{minipage} & \begin{minipage}[b]{\linewidth}\raggedright
\textbf{CNN (\%)}
\end{minipage} & \begin{minipage}[b]{\linewidth}\raggedright
\textbf{Mamba (\%)}
\end{minipage} \\
\midrule
\endhead
Ga & Control & 18 & 64.8 & 64.8 \\
Ga & PD & 27 & 85.2 & 82.7 \\
Ju & Control & 24 & 75.0 & 75.0 \\
Ju & PD & 28 & 79.8 & 83.3 \\
Si & Control & 29 & 79.3 & 77.0 \\
Si & PD & 35 & 69.5 & 59.0 \\
\bottomrule
\end{longtable}

Errors also differ by contributing study (Table 14). Ga controls have the lowest within-study control correctness for both families, whereas Si PD sensitivity is lowest, particularly for Mamba. These patterns can reflect acquisition context, cohort composition, disease expression, walking condition, or interactions among them. Because the study subgroups also differ in HY composition and size, they do not establish an independent causal study effect. Fold-composition and persistent-error tables in Appendix~B further show why small fold differences should not be overinterpreted.

\hypertarget{discussion}{%
\section{4 Discussion}\label{discussion}}

\hypertarget{synthesis-of-empirical-evidence}{%
\subsection{4.1 Synthesis of empirical evidence}\label{synthesis-of-empirical-evidence}}

The audit establishes concrete implementation-level risks rather than retrospective proof that every associated publication was affected. The inspected code paths omit participant grouping, and Table 6 supplies deterministic participant-overlap counterexamples for specified inputs and seeds. These counts are not estimates of the prevalence of leakage across publications. Neither an ungrouped constructor nor close reconstruction of published-style LPGNet fold means establishes which inputs, folds, and random states produced every original result.

In the single-split LSTM experiment, accuracy was 92.50\% with recording-level partitioning and 83.08\% with participant-disjoint partitioning. The validation sets contained different participants and informed development in both arms. The difference therefore describes these partition policies; it is not an independent test estimate or an effect size transferable to other models.

The LPGNet factorial is the central controlled result. On common outer folds, the complete test-control protocols yielded 13.33 percentage points higher participant-level accuracy than their corresponding inner-control protocols under either LP-fitting scope. These are contrasts between complete protocols: the inner arms optimise on an 85\% core subset without final refitting, and \texttt{local\_\_inner} also estimates its LP reference from fewer controls than \texttt{local\_\_test}. The contrasts therefore demonstrate protocol sensitivity; they do not isolate outer-test exposure or estimate the original publication's bias.

The global-versus-local accuracy difference was only 1.82 percentage points under both training-control conditions, with paired participant-bootstrap intervals including zero. This small, uncertain result does not justify using evaluation participants in preprocessing. Preprocessing independence is a requirement on the estimand and information flow, not a rule to invoke only when a large measured performance difference occurs; fold-local estimation remains necessary for a valid primary evaluation.

The direct CNN and Mamba experiments are separate reference benchmarks under participant-independent development, not corroboration of the 13.33-point LPGNet contrast or matched comparisons with LPGNet. Their similar seed-mean AUCs (0.824 and 0.820) establish no clear architectural advantage. The severity- and study-stratified results show how aggregate metrics can conceal subgroup errors, but small clinical denominators (especially nine HY~3 participants) and observational confounding keep those analyses exploratory.

\hypertarget{implications-for-evaluation-and-reproducibility}{%
\subsection{4.2 Implications for evaluation and reproducibility}\label{implications-for-evaluation-and-reproducibility}}

The three-level independence framework is the conceptual contribution linking these results. Partition, preprocessing, and training-control independence are conjunctive requirements; the experiments motivate them jointly rather than estimating three isolated causal effects. The results therefore argue for protocol-complete rather than architecture-only benchmarking. A score reported as ``ten-fold cross-validation'' is incomplete unless the observational unit, fold construction, preprocessing estimation, training control, model selection, and aggregation unit are specified. Two scores can differ substantially while sharing an architecture and nominal fold count. Conversely, similar scores need not imply equivalent validity if one uses outer-test development information.

These findings motivate the following evaluation practices:

\begin{enumerate}
\def\labelenumi{\arabic{enumi}.}
\item
  \textbf{Use stable participant identifiers.} Qualify identities by study, retain all recordings of a participant in one outer partition, and check duplicates and conflicting labels before interpreting scores.
\item
  \textbf{Fit every data-dependent operation inside development.} This includes normalisation, LP or filter estimation, learned representations, feature selection, and any class-dependent reference model.
\item
  \textbf{Keep outer-test data out of training control.} Early stopping, learning-rate scheduling, checkpoint selection, architecture selection, and threshold tuning require an inner participant-disjoint development set or nested resampling.
\item
  \textbf{Distinguish inner validation from final refitting.} Development decisions must use inner data only. Once architecture, hyperparameters, and the epoch or stopping rule have been fixed without outer-test data, a prespecified final refit on all outer-training participants is permissible. The no-refit arms evaluated here estimate a different training protocol, not the only valid final-training procedure.
\item
  \textbf{Define the estimand.} Participant-level pooled OOF metrics, recording-level fold means, and window-level metrics answer different questions. Report aggregation explicitly and avoid equating pooled AUC with mean fold AUC.
\item
  \textbf{Quantify participant-level uncertainty and seed sensitivity.} Participant resampling is useful but conditional on fitted predictions. Multiple training seeds and, where feasible, repeated outer partitions are needed to assess stability beyond that conditional interval.
\item
  \textbf{Release executable provenance.} Fold manifests, qualified IDs, candidate configurations, seeds, source revisions, and OOF predictions make audit claims checkable without inferring them from summary scores.
\end{enumerate}

These recommendations are not additional architectural constraints. They can be applied to classical classifiers, CNNs, state-space models, residual representations, or future architectures. Their purpose is to ensure that comparisons concern the intended unseen-participant task.

\hypertarget{clinical-interpretation}{%
\subsection{4.3 Clinical interpretation}\label{clinical-interpretation}}

At the fixed 0.5 threshold, local\_\_inner identified 83 of 93 participants with PD (89.25\% sensitivity) but correctly classified only 34 of 72 controls (47.22\% specificity). Thus 38 controls, or 52.78\%, would have been flagged for further assessment, while 10 participants with PD would have been missed. The AUC of 0.8359 describes ranking across thresholds; it does not remove the false-positive burden at the operating point actually tested. In a lower-prevalence screening population, false positives could account for an even larger share of referrals if sensitivity and specificity were similar. These data do not establish the optimal threshold or its clinical utility. A different threshold should be chosen on independent development data for a stated clinical purpose and evaluated, unchanged, in an external cohort.

The severity analyses suggest easier detection at more advanced HY stages, with many early-stage errors persisting across models. This is relevant when interpreting aggregate sensitivity: a cohort containing more advanced PD can appear easier than one dominated by early-stage disease. Study-stratified differences further caution against treating the combined Ga, Ju, and Si inventory as a homogeneous sample. Nevertheless, small denominators, observational metadata, and confounding between study and severity preclude causal clinical conclusions. External cohorts, prespecified thresholds, and calibration assessment remain necessary before any clinical claim.

\hypertarget{limitations}{%
\section{5 Limitations}\label{limitations}}

This study has several important limitations. First, all experiments use one public gait resource with a modest number of independent participants. The Ga, Ju, and Si studies provide acquisition and cohort diversity, but random outer folds across their combined inventory are not external-site validation. The small participant denominator also limits precision, particularly for HY~3 and study-specific subgroups.

Second, the \texttt{local\_\_inner} condition remains limited by the inventory and no-refit qualifications defined in Sections~2.1 and 2.4.2; it corrects only the two tested mechanisms and is neither identity-clean nor generally unbiased. The direct benchmark applies exclusions and deduplication, but its curated cohort, folds, preprocessing, candidate selection, and seed schedule differ from the factorial experiment. Its results therefore do not provide a matched architecture ranking against LPGNet.

Third, the factorial experiment uses one outer-fold assignment and one fold-specific seed schedule, not repeated independent experiments. Its paired participant-bootstrap intervals are conditional on fitted OOF predictions and exclude retraining, alternative outer splits, new initialisations, and external-site variability. Equal 13.33-point accuracy differences across LP scopes establish neither across-seed robustness nor absence of interaction; no interaction interval was estimated. The training-quantity and local LP-reference confounding specified in Section~2.4.2 also remains, so matched-data and prespecified final-refit arms are needed to separate those influences. The direct benchmark's three training seeds address initialisation variability only within that separate experiment.

Fourth, the audit is bounded by released artefacts and the LSTM by the limitations in Section~3.3. Neither recovers all original experimental details, and the LSTM is not independent test evidence. We therefore make no claim that all reported results in the associated publications were affected, nor that participant identity is the only information exploited by any model.

Finally, the direct benchmark evaluates a compact prespecified candidate set and a single inner holdout, not the full space of CNN or Mamba architectures. Threshold 0.5 is fixed to avoid outer-test tuning, but no calibration or clinical utility analysis is performed. Severity and study analyses are exploratory. Future work should combine repeated participant-level evaluation with identity-clean external cohorts, prospective threshold specification, calibration, and clinically meaningful error analysis.

\hypertarget{conclusions}{%
\section{6 Conclusions}\label{conclusions}}

Valid unseen-participant evaluation of gait-based PD detection requires the conjunction of participant-disjoint outer partitions, development-only preprocessing, and training control independent of outer-test participants. The audit and LSTM provide complementary evidence of implementation and partition sensitivity, the LPGNet factorial supplies the central controlled result, and the direct CNN/Mamba experiments provide separate reference benchmarks rather than matched comparisons with LPGNet.

Across both LP-fitting scopes, the complete test-control protocols yielded 13.33 percentage points higher participant-level accuracy than their corresponding inner-control protocols. These complete-protocol contrasts cannot be attributed solely to outer-test exposure. The observed global-versus-local accuracy difference was 1.82 percentage points under both training-control conditions, with paired participant-bootstrap intervals including zero; this small and uncertain difference does not make global preprocessing methodologically acceptable. The findings establish neither a universal architecture ranking nor the original publications' bias.

A final refit on all outer-training participants is compatible with independent evaluation when the architecture, hyperparameters and stopping rule have already been fixed using development data alone. The no-refit estimates here answer a different question. Reporting the training population, source of each development decision and participant-level uncertainty makes that distinction visible.

\hypertarget{broader-impact}{%
\section{Broader Impact}\label{broader-impact}}

More rigorous evaluation can reduce unsupported diagnostic claims and improve the reliability of machine-learning research using small clinical cohorts. Conversely, presenting any of the reported classifiers as a validated diagnostic tool could cause harm. This study concerns evaluation methodology on public observational data and does not establish clinical utility, support automated diagnosis, or replace external and prospective validation.

\hypertarget{statements-and-declarations}{%
\section{Statements and Declarations}\label{statements-and-declarations}}

\hypertarget{funding}{%
\subsection{Funding}\label{funding}}

This research received no specific grant from any funding agency in the public, commercial, or not-for-profit sectors.

\hypertarget{competing-interests}{%
\subsection{Competing Interests}\label{competing-interests}}

The author declares no conflict of interest.

\hypertarget{human-rights-and-patient-rights-statement}{%
\subsection{Human-Rights and Patient-Rights Statement}\label{human-rights-and-patient-rights-statement}}

This secondary computational study used only publicly available, de-identified human gait recordings. No new participants were recruited, no interventions were performed, and no identifiable personal data were collected.

\hypertarget{data-availability-and-code-availability}{%
\subsection{Data Availability and Code Availability}\label{data-availability-and-code-availability}}

The anonymous code release contains participant-qualified recording discovery, deterministic split manifests for the direct and LPGNet experiments, the audit replay procedures, complete direct model candidate configurations, training and evaluation routines, LPGNet factorial run manifests, and OOF result exports. The LPGNet support source is pinned at revision \texttt{52a050399d0330ad6dd76cf5499b7d1520e57f4d}; the factorial run records the \texttt{official\_all} inventory, fold seed 0, the single fold-specific seed schedule for inner splitting and training, and the protocol settings reported in Section~2.4.2. External repositories used for the audit are cited separately in Appendix~A and are not mirrors of this submission. Anonymous review access: \url{https://anonymous.4open.science/r/On-the-Validity-of-Machine-Learning-Evaluation-for-Gait--Based-Parkinson-s-Disease-Detection-E050/}.

\hypertarget{credit-author-contributions}{%
\subsection{CRediT Author Contributions}\label{credit-author-contributions}}

The sole author contributed to all CRediT roles: Conceptualization; Data Curation; Formal Analysis; Funding Acquisition; Investigation; Methodology; Project Administration; Resources; Software; Supervision; Validation; Visualization; Writing -- Original Draft; and Writing -- Review \& Editing.

\hypertarget{acknowledgements}{%
\subsection{Acknowledgements}\label{acknowledgements}}

The author thanks the PhysioNet team and the open-source community for making the dataset and computational tools available.

\hypertarget{appendix-a-pinned-implementation-audit}{%
\section{Appendix A: Pinned implementation audit}\label{appendix-a-pinned-implementation-audit}}

The audited sources are the public release accompanying El Maachi et al. {[}10{]}, revision \texttt{c5a6d5f1e2a8a53cc92f020b675fa6ad7243c372}, and the public release accompanying Naimi et al. {[}13{]}, revision \texttt{fb1ace4e6c038a87674bf8ab0610055a19737d2f}. The following repositories are maintained by the external authors and are not links to the present submission's repository:

\begin{itemize}
\item
  El Maachi et al.: \url{https://github.com/imanneelmaachi/Parkinson-disease-detection-and-severity-prediction-from-gait}. In \texttt{src/data\_utils.py}, lines 47--67 collect and shuffle files; lines 75--120 build folds; lines 195--266 load each recording and append its segment-count boundary.
\item
  Naimi et al.: \url{https://github.com/SafwenNaimi/1D-Convolutional-transformer-for-Parkinson-disease-diagnosis-from-gait}. In \texttt{main.py}, lines 197--212 collect and shuffle files; lines 229--276 build folds; lines 349--426 load recordings and append boundaries.
\item
  Nguyen et al. (2022): \url{https://github.com/DucMinhDimitriNguyen/Transformers-for-1D-signals-in-Parkinson-s-disease-detection-from-gait}, revision \texttt{9b888f80d30f7ae703b6d59570c0b2568ac239c0}. In \texttt{src/TransformatorParkinson.ipynb}, recording paths are shuffled, one cumulative boundary is appended per file, and \texttt{separate\_fold} slices those boundaries without participant groups.
\item
  Naimi et al. (2023), HCT: \url{https://github.com/SafwenNaimi/HCT-Hybrid-Convnet-Transformer-for-Parkinson-s-disease-detection-and-severity-prediction-from-gait}, revision \texttt{c4be853cbee879e4455cd13e2f71b641e241a862}. \texttt{Two-Class\_model.py} and \texttt{Multi-class\_model.py} use recording-path shuffling, per-file boundaries, and ungrouped fold slicing.
\item
  Naimi et al. (2025), InceptoFormer: \url{https://github.com/SafwenNaimi/InceptoFormer}, revision \texttt{26d2da8a94661406b2c52ebc8743062b7528fe7b}. \texttt{main.py} uses the per-file \texttt{nb\_data\_per\_person} and \texttt{separate\_fold} pattern without participant grouping.
\item
  Zhang et al. (2025): \url{https://github.com/yiming95/PD_ML_benchmark}, revision \texttt{edcda9b125e262816544e0657ac935afc9e99976}. \texttt{Gait/src/Data.py}, \texttt{Gait/src/main.py}, and \texttt{Gait/src/TransformatorParkinson.ipynb} contain an adapted copy of Nguyen's gait implementation and its ungrouped recording-level fold path.
\item
  Li et al. (2026), SubGaitNet: \url{https://github.com/Ivan020121/SubGaitNet}, revision \texttt{10fc1ab1b57f4e123f884c86fb663de5d0e751da}. \texttt{dataloader.py} extracts \texttt{subject\_id} for label lookup but applies shuffled \texttt{KFold} to the recording-file list without groups.
\item
  Vimalajeewa et al. (2023): \url{https://github.com/vimalajeewaruh/Parkinson}, revision \texttt{59b1bc9741992e9d493e60bd3c7d9861385df206}. \texttt{MatlabFunctions/TrainTestSample.m} applies class-wise \texttt{randperm} to feature rows. The released feature matrices do not expose sufficient row-to-participant provenance for an overlap count.
\item
  Nguyen et al. (2025), Motion2Meaning: \url{https://github.com/hungdothanh/motion2meaning}, revision \texttt{c1c6aec8a021ea6b9d9c1dd66c857d9da88e900c}. \texttt{train.ipynb} applies \texttt{torch.utils.data.random\_split} to gait segments and ordinary \texttt{StratifiedKFold} in nested evaluation. The training recordings required for complete reconstruction are not released.
\item
  Zhao et al. (2022a), ASTCapsNet: \url{https://github.com/zhaoaite/ASTCapsNet}, revision \texttt{b9a13df952af65f13d3006df923d0ed5646915d4}. \texttt{utils.py} applies \texttt{train\_test\_split} to precomputed gait arrays without groups. \texttt{download\_data.py} handles MNIST and Fashion-MNIST rather than the Parkinson arrays, so array provenance is unavailable.
\item
  Mittra and Rustagi (2018): \url{https://github.com/mittrayash/Parkinson-s-Disease-Detection-using-Gait-Analysis}, revision \texttt{81ac9d698f87e04c36f677297d9e3dc438f9351c}. The released \texttt{merge\_datasets\_*.ipynb} and related analysis notebooks apply \texttt{train\_test\_split} to transformed rows without participant groups; complete row-to-participant provenance is not established.
\item
  Zhao et al. (2022b), CorrMNN: \url{https://github.com/zhaoaite/CorrMNN}, revision \texttt{f88a70a199b462e9f3648da3ffdc5ee80a3e5f02}. \texttt{fusionmodel.py}, \texttt{bilstm.py}, \texttt{cnn.py}, \texttt{force\_channel.py}, and \texttt{time\_channel.py} contain ungrouped \texttt{train\_test\_split} paths. Their local precomputed arrays prevent complete participant-provenance and exact-fold reconstruction.
\end{itemize}

Line ranges refer to the pinned revisions. The first two implementations use participant IDs when obtaining some labels, but not as the grouping unit of these fold constructors. The audit makes no inference about unpublished revisions or manually curated training subsets.

For the ten additional repositories, filenames and function names identify the relevant operations where notebook line numbers are unstable. The first five establish ungrouped recording-file partitioning; the latter five establish ungrouped row- or segment-level operations, but incomplete participant provenance prevents numerical overlap counts and exact published-fold reconstruction. The Nguyen, HCT, InceptoFormer, and Zhang entries share the implementation lineage described in Section~3.2, with Zhang's gait code adapted from Nguyen's release. They are therefore not independent splitting protocols. These source findings do not establish that any audited model memorised participant identity.

The official \url{https://physionet.org/files/gaitpdb/1.0.0/SHA256SUMS.txt} inventory was retrieved on 8 November 2026 and replayed using the procedure in Section~2.2. Its SHA-256 digest is \texttt{44903ce52d5428ba218a9cdfd60d5646ab6674df4926233c756ae7c3c7cd50ec}. The corresponding audit snapshot is retained locally and is separate from the executable code release. The control replays use matching sensor filenames, study-qualified participant IDs, and the specified control subsets. The SubGaitNet replay uses all 306 sensor recordings, each of which has a participant ID in the official \url{https://physionet.org/files/gaitpdb/1.0.0/demographics.xls} metadata. These replays do not fetch waveforms or execute external training code. A fresh Python pseudorandom generator with seed 42 shuffles each control subset before applying the stated fold-zero arithmetic. For SubGaitNet, the sorted inventory is permuted with NumPy seed 42 before five-fold shuffled \texttt{KFold}; fold zero holds out 62 recordings and shares 29 participant IDs with training. Grouping all recordings by participant before allocation eliminates overlap by construction, not through improved model accuracy.

The official recording layout is documented at \url{https://physionet.org/files/gaitpdb/1.0.0/format.txt}. Study prefixes are retained throughout identity extraction. No additional suffix-to-condition mapping is inferred from filename order.

\hypertarget{lpgnet-implementation-provenance}{%
\subsection{LPGNet implementation provenance}\label{lpgnet-implementation-provenance}}

The original LPGNet repository is \url{https://github.com/devalab/parkinsonsfromgait}, revision 4fc1fd15905be7e581832244d90d2a5793cfc893. The released preprocessing script, src/generateLPresidual.m, fits the LP reference and exports residuals. The main notebook, src/Original.ipynb, loads those residuals, trains both stages and evaluates the recording predictions. Table 15 distinguishes these files from gait/tf\_notebook\_support.py in the reconstruction (support revision 52a050399d0330ad6dd76cf5499b7d1520e57f4d).

Table~15 maps the relevant operations to source locations. Notebook cells are zero-based indices in the pinned notebook; line ranges within a cell are one-based source lines, not notebook JSON lines. MATLAB and Python file line ranges are also one-based.

\noindent\textbf{Tab. 15.} LPGNet implementation provenance at the pinned released and local support revisions.

\begin{longtable}[]{@{}
  >{\raggedright\arraybackslash}p{(\columnwidth - 4\tabcolsep) * \real{0.1799}}
  >{\raggedright\arraybackslash}p{(\columnwidth - 4\tabcolsep) * \real{0.4200}}
  >{\raggedright\arraybackslash}p{(\columnwidth - 4\tabcolsep) * \real{0.4000}}@{}}
% (duplicate of Tab. paragraph) \caption{LPGNet implementation provenance at the pinned released and local support revisions.}\tabularnewline
\toprule
\begin{minipage}[b]{\linewidth}\raggedright
\textbf{Operation}
\end{minipage} & \begin{minipage}[b]{\linewidth}\raggedright
\textbf{Released implementation}
\end{minipage} & \begin{minipage}[b]{\linewidth}\raggedright
\textbf{Reconstruction implementation}
\end{minipage} \\
\midrule
\endfirsthead
\toprule
\begin{minipage}[b]{\linewidth}\raggedright
\textbf{Operation}
\end{minipage} & \begin{minipage}[b]{\linewidth}\raggedright
\textbf{Released implementation}
\end{minipage} & \begin{minipage}[b]{\linewidth}\raggedright
\textbf{Reconstruction implementation}
\end{minipage} \\
\midrule
\endhead
Data loading & generateLPresidual.m, lines 4--31: read, filter and decimate controls. Original.ipynb, cells 2--4 and 6: load residual recordings and participant labels. & \texttt{load\_inputs}, lines 519--547: checksum-verified raw inventory and study-qualified participant identities. \\
Global LP fitting & generateLPresidual.m, lines 42--59: estimate channel scales and order-11 predictors on the concatenated controls; lines 63--95: apply them to the recordings. & \texttt{fit\_lp} and \texttt{apply\_lp}, lines 550--568; \texttt{NotebookExperiment.factorial}, lines 823--825, supplies the complete inventory for the global conditions. \\
Fold-local LP fitting & No fold-local path in this preprocessing script; the released fit is global. & \texttt{NotebookExperiment.features}, lines 640--652, fits only controls in the permitted training set; \texttt{factorial}, lines 827--828, selects this path for local conditions. \\
Outer folds and outer-test training control & Original.ipynb, cell 8, lines 1 and 16--24: stratify participants and retrieve their recordings; lines 87--89 and 132--134: validation uses the outer-test recordings in both stages. & \texttt{outer\_folds}, lines 581--593, and \texttt{subject\_split}, lines 571--578, implement grouped outer and inner partitions; \texttt{factorial}, line 822, selects outer-test or inner-only training control. \\
Early stopping and LR scheduling & Cell 8, lines 74--89 and 120--134: \texttt{EarlyStopping} and \texttt{ReduceLROnPlateau} monitor \texttt{val\_loss}; patience is 25 and 14, respectively, best weights are restored, and the LR factor is 0.25. & \texttt{safe\_fit}, lines 439--516: explicit validation-loss checkpointing, stopping, best-model restoration, and LR reduction. \\
Two-stage training & Cell 8, lines 52--71 and 73--94: window-classifier definition and fitting; lines 98--134: extraction and freezing of the \texttt{embedding} backbone, new recording head, and second-stage fitting. & \texttt{build\_lpgnet}, lines 114--128; \texttt{build\_recording\_model}, lines 148--153; and \texttt{NotebookExperiment.train}, lines 660--690. \\
Evaluation and aggregation & Cell 8, lines 139--158: recording predictions, threshold 0.5, and per-fold recording metrics; lines 166--168: means and standard deviations across folds. & \texttt{NotebookExperiment.predict}, lines 692--718, retains recording OOF rows. The reconstruction notebook, cell 6, lines 46--77 (\texttt{participant\_oof} and \texttt{summarize\_oof}), called by \texttt{summary\_tables}, lines 921--930, additionally averages probabilities within each participant before participant-level scoring. \\
\bottomrule
\end{longtable}

\hypertarget{reconstruction-departures.}{%
\paragraph{Reconstruction departures.}\label{reconstruction-departures.}}

MATLAB \texttt{lpc} and the legacy TensorFlow/Keras calls were reimplemented using an autocorrelation/Toeplitz LP solve and modern Keras. The modern \texttt{SeparableConv1D} path applies L2 regularisation separately to depthwise and pointwise kernels. These substitutions preserve the specified data flow, architecture, and optimisation controls, but do not establish bitwise equivalence to the historical runtime.

\hypertarget{local-evaluation-modifications.}{%
\paragraph{Local evaluation modifications.}\label{local-evaluation-modifications.}}

The reconstruction adds study-qualified participant IDs, partition checks, fold-local LP fitting and inner-only training control. The inner arms hold out 15\% of outer-training participants and do not refit on the full outer-training pool. The released notebook itself already splits the patient list (Original.ipynb, cell 8), not individual recordings. Participant-level aggregation is additional reporting: the released-style recording-level fold means are in Table 9, whereas Table 6 reports the metadata-only partition replay.

\hypertarget{appendix-b-direct-benchmark-configurations-and-secondary-results}{%
\section{Appendix B: Direct Benchmark Configurations and Secondary Results}\label{appendix-b-direct-benchmark-configurations-and-secondary-results}}

\renewcommand{\tablefontsize}{\scriptsize}\setlength{\tabcolsep}{3pt}

Candidate zero in each family is the reference described in Section~2.5; the other seven candidates were generated by frozen random search with search seed 90210. The declared space included contexts of 500, 1,000, and 2,000 samples; training-statistic or recording normalisation; maximum or mean/std pooling; dropout from 0 to 0.3; log-uniform AdamW learning rates from \(2.5 \times 10^{- 5}\) to \(3 \times 10^{- 4}\); and weight decay from \(10^{- 4}\) to \(10^{- 2}\). CNN widths were 32, 48, or 64 with kernel 5 or 7; Mamba widths were 32, 64, or 128, state widths 16 or 32, and convolution widths 8, 16, or 32. Although the declared spaces allowed three to four CNN blocks and one to two Mamba blocks, all eight sampled candidates in each family use four and two blocks, respectively. The tables therefore describe the configurations actually trained, not merely the nominal search bounds.

\begin{landscape}
\noindent\textbf{Tab. 16.} All eight CNN candidates. Context is measured in samples at 100 Hz; Norm denotes training-statistic (Train) or complete-recording (Rec) normalisation. Pooling is mean/std (MS) or maximum (Max). \(K\) is convolution width, \(S\) is Mamba state width, RF is the CNN pre-pooling receptive field in samples, and Params includes all model parameters. Selected counts are over 30 outer-fold/seed tasks.

\begin{longtable}[]{@{}
  >{\raggedright\arraybackslash}p{(\columnwidth - 26\tabcolsep) * \real{0.0849}}
  >{\raggedright\arraybackslash}p{(\columnwidth - 26\tabcolsep) * \real{0.0566}}
  >{\raggedright\arraybackslash}p{(\columnwidth - 26\tabcolsep) * \real{0.0566}}
  >{\raggedright\arraybackslash}p{(\columnwidth - 26\tabcolsep) * \real{0.0377}}
  >{\raggedright\arraybackslash}p{(\columnwidth - 26\tabcolsep) * \real{0.0377}}
  >{\raggedright\arraybackslash}p{(\columnwidth - 26\tabcolsep) * \real{0.0755}}
  >{\raggedright\arraybackslash}p{(\columnwidth - 26\tabcolsep) * \real{0.0755}}
  >{\raggedright\arraybackslash}p{(\columnwidth - 26\tabcolsep) * \real{0.0661}}
  >{\raggedright\arraybackslash}p{(\columnwidth - 26\tabcolsep) * \real{0.0755}}
  >{\raggedright\arraybackslash}p{(\columnwidth - 26\tabcolsep) * \real{0.0943}}
  >{\raggedright\arraybackslash}p{(\columnwidth - 26\tabcolsep) * \real{0.1132}}
  >{\raggedright\arraybackslash}p{(\columnwidth - 26\tabcolsep) * \real{0.0943}}
  >{\raggedright\arraybackslash}p{(\columnwidth - 26\tabcolsep) * \real{0.0566}}
  >{\raggedright\arraybackslash}p{(\columnwidth - 26\tabcolsep) * \real{0.0755}}@{}}
% (duplicate of Tab. paragraph) \caption{All eight CNN candidates. Context is measured in samples at 100 Hz; Norm denotes training-statistic (Train) or complete-recording (Rec) normalization. Pooling is mean/std (MS) or maximum (Max). K is convolution width, S is Mamba state width, RF is the CNN pre-pooling receptive field in samples, and Params includes all model parameters. Selected counts are over 30 outer-fold/seed tasks.}\tabularnewline
\toprule
\begin{minipage}[b]{\linewidth}\raggedright
\textbf{ID}
\end{minipage} & \begin{minipage}[b]{\linewidth}\raggedright
\textbf{Width}
\end{minipage} & \begin{minipage}[b]{\linewidth}\raggedright
\textbf{Blocks}
\end{minipage} & \begin{minipage}[b]{\linewidth}\raggedright
\[K\]
\end{minipage} & \begin{minipage}[b]{\linewidth}\raggedright
\[S\]
\end{minipage} & \begin{minipage}[b]{\linewidth}\raggedright
\textbf{Context}
\end{minipage} & \begin{minipage}[b]{\linewidth}\raggedright
\textbf{Norm}
\end{minipage} & \begin{minipage}[b]{\linewidth}\raggedright
\textbf{Pool}
\end{minipage} & \begin{minipage}[b]{\linewidth}\raggedright
\textbf{Dropout}
\end{minipage} & \begin{minipage}[b]{\linewidth}\raggedright
\textbf{LR}
\end{minipage} & \begin{minipage}[b]{\linewidth}\raggedright
\textbf{Weight decay}
\end{minipage} & \begin{minipage}[b]{\linewidth}\raggedright
\textbf{Params}
\end{minipage} & \begin{minipage}[b]{\linewidth}\raggedright
\textbf{RF}
\end{minipage} & \begin{minipage}[b]{\linewidth}\raggedright
\textbf{Selected}
\end{minipage} \\
\midrule
\endfirsthead
\toprule
\begin{minipage}[b]{\linewidth}\raggedright
\textbf{ID}
\end{minipage} & \begin{minipage}[b]{\linewidth}\raggedright
\textbf{Width}
\end{minipage} & \begin{minipage}[b]{\linewidth}\raggedright
\textbf{Blocks}
\end{minipage} & \begin{minipage}[b]{\linewidth}\raggedright
\[K\]
\end{minipage} & \begin{minipage}[b]{\linewidth}\raggedright
\[S\]
\end{minipage} & \begin{minipage}[b]{\linewidth}\raggedright
\textbf{Context}
\end{minipage} & \begin{minipage}[b]{\linewidth}\raggedright
\textbf{Norm}
\end{minipage} & \begin{minipage}[b]{\linewidth}\raggedright
\textbf{Pool}
\end{minipage} & \begin{minipage}[b]{\linewidth}\raggedright
\textbf{Dropout}
\end{minipage} & \begin{minipage}[b]{\linewidth}\raggedright
\textbf{LR}
\end{minipage} & \begin{minipage}[b]{\linewidth}\raggedright
\textbf{Weight decay}
\end{minipage} & \begin{minipage}[b]{\linewidth}\raggedright
\textbf{Params}
\end{minipage} & \begin{minipage}[b]{\linewidth}\raggedright
\textbf{RF}
\end{minipage} & \begin{minipage}[b]{\linewidth}\raggedright
\textbf{Selected}
\end{minipage} \\
\midrule
\endhead
\texttt{cnn\_00} & 32 & 4 & 7 & -- & 1000 & Train & MS & 0.2 & \(0.0001\) & \(0.001\) & 58,914 & 181 & 5 \\
\texttt{cnn\_01} & 64 & 4 & 5 & -- & 500 & Rec & MS & 0.3 & \(0.0002983\) & \(0.00112\) & 166,978 & 121 & 1 \\
\texttt{cnn\_02} & 48 & 4 & 7 & -- & 500 & Train & Max & 0.1 & \(3.675 \times 10^{- 5}\) & \(0.002638\) & 131,282 & 181 & 1 \\
\texttt{cnn\_03} & 32 & 4 & 7 & -- & 2000 & Train & Max & 0.1 & \(0.0002122\) & \(0.0009561\) & 58,850 & 181 & 2 \\
\texttt{cnn\_04} & 48 & 4 & 7 & -- & 2000 & Rec & MS & 0.2 & \(0.0001591\) & \(0.0001955\) & 131,378 & 181 & 2 \\
\texttt{cnn\_05} & 32 & 4 & 5 & -- & 500 & Train & MS & 0.2 & \(3.977 \times 10^{- 5}\) & \(0.001939\) & 42,530 & 121 & 5 \\
\texttt{cnn\_06} & 32 & 4 & 7 & -- & 1000 & Rec & MS & 0.1 & \(2.641 \times 10^{- 5}\) & \(0.001418\) & 58,914 & 181 & 9 \\
\texttt{cnn\_07} & 48 & 4 & 7 & -- & 500 & Rec & Max & 0.2 & \(3.499 \times 10^{- 5}\) & \(0.002701\) & 131,282 & 181 & 5 \\
\bottomrule
\end{longtable}

\noindent\textbf{Tab. 17.} All eight Mamba candidates. Context is measured in samples at 100 Hz; Norm denotes training-statistic (Train) or complete-recording (Rec) normalisation. Pooling is mean/std (MS) or maximum (Max). \(K\) is convolution width, \(S\) is Mamba state width, RF is the CNN pre-pooling receptive field in samples, and Params includes all model parameters. Selected counts are over 30 outer-fold/seed tasks.

\begin{longtable}[]{@{}
  >{\raggedright\arraybackslash}p{(\columnwidth - 26\tabcolsep) * \real{0.0849}}
  >{\raggedright\arraybackslash}p{(\columnwidth - 26\tabcolsep) * \real{0.0566}}
  >{\raggedright\arraybackslash}p{(\columnwidth - 26\tabcolsep) * \real{0.0566}}
  >{\raggedright\arraybackslash}p{(\columnwidth - 26\tabcolsep) * \real{0.0377}}
  >{\raggedright\arraybackslash}p{(\columnwidth - 26\tabcolsep) * \real{0.0377}}
  >{\raggedright\arraybackslash}p{(\columnwidth - 26\tabcolsep) * \real{0.0755}}
  >{\raggedright\arraybackslash}p{(\columnwidth - 26\tabcolsep) * \real{0.0755}}
  >{\raggedright\arraybackslash}p{(\columnwidth - 26\tabcolsep) * \real{0.0661}}
  >{\raggedright\arraybackslash}p{(\columnwidth - 26\tabcolsep) * \real{0.0755}}
  >{\raggedright\arraybackslash}p{(\columnwidth - 26\tabcolsep) * \real{0.0943}}
  >{\raggedright\arraybackslash}p{(\columnwidth - 26\tabcolsep) * \real{0.1132}}
  >{\raggedright\arraybackslash}p{(\columnwidth - 26\tabcolsep) * \real{0.0943}}
  >{\raggedright\arraybackslash}p{(\columnwidth - 26\tabcolsep) * \real{0.0566}}
  >{\raggedright\arraybackslash}p{(\columnwidth - 26\tabcolsep) * \real{0.0755}}@{}}
% (duplicate of Tab. paragraph) \caption{All eight Mamba candidates. Context is measured in samples at 100 Hz; Norm denotes training-statistic (Train) or complete-recording (Rec) normalization. Pooling is mean/std (MS) or maximum (Max). K is convolution width, S is Mamba state width, RF is the CNN pre-pooling receptive field in samples, and Params includes all model parameters. Selected counts are over 30 outer-fold/seed tasks.}\tabularnewline
\toprule
\begin{minipage}[b]{\linewidth}\raggedright
\textbf{ID}
\end{minipage} & \begin{minipage}[b]{\linewidth}\raggedright
\textbf{Width}
\end{minipage} & \begin{minipage}[b]{\linewidth}\raggedright
\textbf{Blocks}
\end{minipage} & \begin{minipage}[b]{\linewidth}\raggedright
\[K\]
\end{minipage} & \begin{minipage}[b]{\linewidth}\raggedright
\[S\]
\end{minipage} & \begin{minipage}[b]{\linewidth}\raggedright
\textbf{Context}
\end{minipage} & \begin{minipage}[b]{\linewidth}\raggedright
\textbf{Norm}
\end{minipage} & \begin{minipage}[b]{\linewidth}\raggedright
\textbf{Pool}
\end{minipage} & \begin{minipage}[b]{\linewidth}\raggedright
\textbf{Dropout}
\end{minipage} & \begin{minipage}[b]{\linewidth}\raggedright
\textbf{LR}
\end{minipage} & \begin{minipage}[b]{\linewidth}\raggedright
\textbf{Weight decay}
\end{minipage} & \begin{minipage}[b]{\linewidth}\raggedright
\textbf{Params}
\end{minipage} & \begin{minipage}[b]{\linewidth}\raggedright
\textbf{RF}
\end{minipage} & \begin{minipage}[b]{\linewidth}\raggedright
\textbf{Selected}
\end{minipage} \\
\midrule
\endfirsthead
\toprule
\begin{minipage}[b]{\linewidth}\raggedright
\textbf{ID}
\end{minipage} & \begin{minipage}[b]{\linewidth}\raggedright
\textbf{Width}
\end{minipage} & \begin{minipage}[b]{\linewidth}\raggedright
\textbf{Blocks}
\end{minipage} & \begin{minipage}[b]{\linewidth}\raggedright
\[K\]
\end{minipage} & \begin{minipage}[b]{\linewidth}\raggedright
\[S\]
\end{minipage} & \begin{minipage}[b]{\linewidth}\raggedright
\textbf{Context}
\end{minipage} & \begin{minipage}[b]{\linewidth}\raggedright
\textbf{Norm}
\end{minipage} & \begin{minipage}[b]{\linewidth}\raggedright
\textbf{Pool}
\end{minipage} & \begin{minipage}[b]{\linewidth}\raggedright
\textbf{Dropout}
\end{minipage} & \begin{minipage}[b]{\linewidth}\raggedright
\textbf{LR}
\end{minipage} & \begin{minipage}[b]{\linewidth}\raggedright
\textbf{Weight decay}
\end{minipage} & \begin{minipage}[b]{\linewidth}\raggedright
\textbf{Params}
\end{minipage} & \begin{minipage}[b]{\linewidth}\raggedright
\textbf{RF}
\end{minipage} & \begin{minipage}[b]{\linewidth}\raggedright
\textbf{Selected}
\end{minipage} \\
\midrule
\endhead
\texttt{mamba\_00} & 64 & 2 & 16 & 16 & 1000 & Train & MS & 0.2 & \(0.0001\) & \(0.001\) & 70,210 & -- & 6 \\
\texttt{mamba\_01} & 128 & 2 & 16 & 16 & 500 & Rec & MS & 0.3 & \(0.0002983\) & \(0.00112\) & 242,818 & -- & 3 \\
\texttt{mamba\_02} & 64 & 2 & 32 & 16 & 500 & Train & Max & 0.1 & \(3.675 \times 10^{- 5}\) & \(0.002638\) & 74,178 & -- & 3 \\
\texttt{mamba\_03} & 32 & 2 & 16 & 16 & 2000 & Train & Max & 0.1 & \(0.0002122\) & \(0.0009561\) & 22,242 & -- & 3 \\
\texttt{mamba\_04} & 64 & 2 & 16 & 16 & 2000 & Rec & MS & 0.2 & \(0.0001591\) & \(0.0001955\) & 70,210 & -- & 3 \\
\texttt{mamba\_05} & 32 & 2 & 8 & 16 & 500 & Train & MS & 0.2 & \(3.977 \times 10^{- 5}\) & \(0.001939\) & 21,282 & -- & 2 \\
\texttt{mamba\_06} & 32 & 2 & 32 & 32 & 1000 & Rec & MS & 0.1 & \(2.641 \times 10^{- 5}\) & \(0.001418\) & 30,498 & -- & 2 \\
\texttt{mamba\_07} & 64 & 2 & 16 & 16 & 500 & Rec & Max & 0.2 & \(3.499 \times 10^{- 5}\) & \(0.002701\) & 70,082 & -- & 8 \\
\bottomrule
\end{longtable}
\end{landscape}

\noindent\textbf{Tab. 18.} Participant-level OOF metrics for each direct model and seed (161 participants per row). Accuracy, balanced accuracy, macro-F1, sensitivity and specificity are percentages. NLL and Brier score use unthresholded probabilities; counts are TN/FP/FN/TP.

\begin{longtable}[]{@{}
  >{\raggedright\arraybackslash}p{(\columnwidth - 20\tabcolsep) * \real{0.0764}}
  >{\raggedright\arraybackslash}p{(\columnwidth - 20\tabcolsep) * \real{0.0607}}
  >{\raggedright\arraybackslash}p{(\columnwidth - 20\tabcolsep) * \real{0.0750}}
  >{\raggedright\arraybackslash}p{(\columnwidth - 20\tabcolsep) * \real{0.0871}}
  >{\raggedright\arraybackslash}p{(\columnwidth - 20\tabcolsep) * \real{0.0914}}
  >{\raggedright\arraybackslash}p{(\columnwidth - 20\tabcolsep) * \real{0.0807}}
  >{\raggedright\arraybackslash}p{(\columnwidth - 20\tabcolsep) * \real{0.0807}}
  >{\raggedright\arraybackslash}p{(\columnwidth - 20\tabcolsep) * \real{0.0728}}
  >{\raggedright\arraybackslash}p{(\columnwidth - 20\tabcolsep) * \real{0.0728}}
  >{\raggedright\arraybackslash}p{(\columnwidth - 20\tabcolsep) * \real{0.0757}}
  >{\raggedright\arraybackslash}p{(\columnwidth - 20\tabcolsep) * \real{0.2266}}@{}}
% (duplicate of Tab. paragraph) \caption{Participant-level OOF metrics for each direct model and seed (161 participants per row). Accuracy, balanced accuracy, macro-F1, sensitivity and specificity are percentages. NLL and Brier score use unthresholded probabilities; counts are TN/FP/FN/TP.}\tabularnewline
\toprule
\begin{minipage}[b]{\linewidth}\raggedright
\textbf{Model}
\end{minipage} & \begin{minipage}[b]{\linewidth}\raggedright
\textbf{Seed}
\end{minipage} & \begin{minipage}[b]{\linewidth}\raggedright
\textbf{Acc.}
\end{minipage} & \begin{minipage}[b]{\linewidth}\raggedright
\textbf{Bal. acc.}
\end{minipage} & \begin{minipage}[b]{\linewidth}\raggedright
\textbf{Macro-F1}
\end{minipage} & \begin{minipage}[b]{\linewidth}\raggedright
\textbf{Sens.}
\end{minipage} & \begin{minipage}[b]{\linewidth}\raggedright
\textbf{Spec.}
\end{minipage} & \begin{minipage}[b]{\linewidth}\raggedright
\textbf{AUC}
\end{minipage} & \begin{minipage}[b]{\linewidth}\raggedright
\textbf{NLL}
\end{minipage} & \begin{minipage}[b]{\linewidth}\raggedright
\textbf{Brier}
\end{minipage} & \begin{minipage}[b]{\linewidth}\raggedright
\textbf{TN/FP/FN/TP}
\end{minipage} \\
\midrule
\endfirsthead
\toprule
\begin{minipage}[b]{\linewidth}\raggedright
\textbf{Model}
\end{minipage} & \begin{minipage}[b]{\linewidth}\raggedright
\textbf{Seed}
\end{minipage} & \begin{minipage}[b]{\linewidth}\raggedright
\textbf{Acc.}
\end{minipage} & \begin{minipage}[b]{\linewidth}\raggedright
\textbf{Bal. acc.}
\end{minipage} & \begin{minipage}[b]{\linewidth}\raggedright
\textbf{Macro-F1}
\end{minipage} & \begin{minipage}[b]{\linewidth}\raggedright
\textbf{Sens.}
\end{minipage} & \begin{minipage}[b]{\linewidth}\raggedright
\textbf{Spec.}
\end{minipage} & \begin{minipage}[b]{\linewidth}\raggedright
\textbf{AUC}
\end{minipage} & \begin{minipage}[b]{\linewidth}\raggedright
\textbf{NLL}
\end{minipage} & \begin{minipage}[b]{\linewidth}\raggedright
\textbf{Brier}
\end{minipage} & \begin{minipage}[b]{\linewidth}\raggedright
\textbf{TN/FP/FN/TP}
\end{minipage} \\
\midrule
\endhead
CNN & 42 & 74.53 & 74.25 & 74.21 & 76.67 & 71.83 & 0.805 & 0.573 & 0.186 & 51/20/21/69 \\
CNN & 123 & 77.02 & 76.77 & 76.73 & 78.89 & 74.65 & 0.836 & 0.573 & 0.169 & 53/18/19/71 \\
CNN & 2026 & 76.40 & 76.36 & 76.19 & 76.67 & 76.06 & 0.831 & 0.533 & 0.165 & 54/17/21/69 \\
MAMBA & 42 & 72.05 & 72.32 & 71.94 & 70.00 & 74.65 & 0.825 & 0.546 & 0.185 & 53/18/27/63 \\
MAMBA & 123 & 73.29 & 73.14 & 73.03 & 74.44 & 71.83 & 0.805 & 0.579 & 0.191 & 51/20/23/67 \\
MAMBA & 2026 & 75.16 & 74.95 & 74.88 & 76.67 & 73.24 & 0.831 & 0.532 & 0.172 & 52/19/21/69 \\
\bottomrule
\end{longtable}

\noindent\textbf{Tab. 19.} Secondary pooled window-level OOF metrics. Accuracy, balanced accuracy, macro-F1, sensitivity, and specificity are percentages.

\begin{longtable}[]{@{}
  >{\raggedright\arraybackslash}p{(\columnwidth - 18\tabcolsep) * \real{0.0889}}
  >{\raggedright\arraybackslash}p{(\columnwidth - 18\tabcolsep) * \real{0.0779}}
  >{\raggedright\arraybackslash}p{(\columnwidth - 18\tabcolsep) * \real{0.1223}}
  >{\raggedright\arraybackslash}p{(\columnwidth - 18\tabcolsep) * \real{0.0888}}
  >{\raggedright\arraybackslash}p{(\columnwidth - 18\tabcolsep) * \real{0.1111}}
  >{\raggedright\arraybackslash}p{(\columnwidth - 18\tabcolsep) * \real{0.1111}}
  >{\raggedright\arraybackslash}p{(\columnwidth - 18\tabcolsep) * \real{0.1000}}
  >{\raggedright\arraybackslash}p{(\columnwidth - 18\tabcolsep) * \real{0.1000}}
  >{\raggedright\arraybackslash}p{(\columnwidth - 18\tabcolsep) * \real{0.0888}}
  >{\raggedright\arraybackslash}p{(\columnwidth - 18\tabcolsep) * \real{0.1111}}@{}}
% (duplicate of Tab. paragraph) \caption{Secondary pooled window-level OOF metrics. Accuracy, balanced accuracy, macro-F1, sensitivity, and specificity are percentages.}\tabularnewline
\toprule
\begin{minipage}[b]{\linewidth}\raggedright
\textbf{Model}
\end{minipage} & \begin{minipage}[b]{\linewidth}\raggedright
\textbf{Seed}
\end{minipage} & \begin{minipage}[b]{\linewidth}\raggedright
\textbf{Windows}
\end{minipage} & \begin{minipage}[b]{\linewidth}\raggedright
\textbf{Acc.}
\end{minipage} & \begin{minipage}[b]{\linewidth}\raggedright
\textbf{Bal. acc.}
\end{minipage} & \begin{minipage}[b]{\linewidth}\raggedright
\textbf{Macro-F1}
\end{minipage} & \begin{minipage}[b]{\linewidth}\raggedright
\textbf{Sens.}
\end{minipage} & \begin{minipage}[b]{\linewidth}\raggedright
\textbf{Spec.}
\end{minipage} & \begin{minipage}[b]{\linewidth}\raggedright
\textbf{AUC}
\end{minipage} & \begin{minipage}[b]{\linewidth}\raggedright
\textbf{NLL}
\end{minipage} \\
\midrule
\endfirsthead
\toprule
\begin{minipage}[b]{\linewidth}\raggedright
\textbf{Model}
\end{minipage} & \begin{minipage}[b]{\linewidth}\raggedright
\textbf{Seed}
\end{minipage} & \begin{minipage}[b]{\linewidth}\raggedright
\textbf{Windows}
\end{minipage} & \begin{minipage}[b]{\linewidth}\raggedright
\textbf{Acc.}
\end{minipage} & \begin{minipage}[b]{\linewidth}\raggedright
\textbf{Bal. acc.}
\end{minipage} & \begin{minipage}[b]{\linewidth}\raggedright
\textbf{Macro-F1}
\end{minipage} & \begin{minipage}[b]{\linewidth}\raggedright
\textbf{Sens.}
\end{minipage} & \begin{minipage}[b]{\linewidth}\raggedright
\textbf{Spec.}
\end{minipage} & \begin{minipage}[b]{\linewidth}\raggedright
\textbf{AUC}
\end{minipage} & \begin{minipage}[b]{\linewidth}\raggedright
\textbf{NLL}
\end{minipage} \\
\midrule
\endhead
CNN & 42 & 4,097 & 73.96 & 71.77 & 71.01 & 77.85 & 65.70 & 0.788 & 0.611 \\
CNN & 123 & 4,749 & 78.18 & 77.56 & 75.99 & 79.26 & 75.87 & 0.821 & 0.825 \\
CNN & 2026 & 3,715 & 74.43 & 74.49 & 72.78 & 74.30 & 74.68 & 0.798 & 0.635 \\
MAMBA & 42 & 4,846 & 75.30 & 74.95 & 73.36 & 75.97 & 73.93 & 0.825 & 0.625 \\
MAMBA & 123 & 4,142 & 75.49 & 74.95 & 73.15 & 76.40 & 73.51 & 0.801 & 0.578 \\
MAMBA & 2026 & 4,377 & 77.61 & 76.30 & 74.97 & 79.74 & 72.86 & 0.830 & 0.516 \\
\bottomrule
\end{longtable}

\noindent\textbf{Tab. 20.} Outer-fold composition and seed-mean participant accuracy. Advanced PD denotes HY 2.5 or 3 among the nine PD participants in each fold.

\begin{longtable}[]{@{}
  >{\raggedright\arraybackslash}p{(\columnwidth - 8\tabcolsep) * \real{0.1000}}
  >{\raggedright\arraybackslash}p{(\columnwidth - 8\tabcolsep) * \real{0.1800}}
  >{\raggedright\arraybackslash}p{(\columnwidth - 8\tabcolsep) * \real{0.1800}}
  >{\raggedright\arraybackslash}p{(\columnwidth - 8\tabcolsep) * \real{0.2700}}
  >{\raggedright\arraybackslash}p{(\columnwidth - 8\tabcolsep) * \real{0.2700}}@{}}
% (duplicate of Tab. paragraph) \caption{Outer-fold composition and seed-mean participant accuracy. Advanced PD denotes HY 2.5 or 3 among the nine PD participants in each fold.}\tabularnewline
\toprule
\begin{minipage}[b]{\linewidth}\raggedright
\textbf{Fold}
\end{minipage} & \begin{minipage}[b]{\linewidth}\raggedright
\textbf{Participants}
\end{minipage} & \begin{minipage}[b]{\linewidth}\raggedright
\textbf{Advanced PD}
\end{minipage} & \begin{minipage}[b]{\linewidth}\raggedright
\textbf{CNN accuracy (\%)}
\end{minipage} & \begin{minipage}[b]{\linewidth}\raggedright
\textbf{Mamba accuracy (\%)}
\end{minipage} \\
\midrule
\endfirsthead
\toprule
\begin{minipage}[b]{\linewidth}\raggedright
\textbf{Fold}
\end{minipage} & \begin{minipage}[b]{\linewidth}\raggedright
\textbf{Participants}
\end{minipage} & \begin{minipage}[b]{\linewidth}\raggedright
\textbf{Advanced PD}
\end{minipage} & \begin{minipage}[b]{\linewidth}\raggedright
\textbf{CNN accuracy (\%)}
\end{minipage} & \begin{minipage}[b]{\linewidth}\raggedright
\textbf{Mamba accuracy (\%)}
\end{minipage} \\
\midrule
\endhead
1 & 17 & 4/9 & 78.4 & 70.6 \\
2 & 16 & 2/9 & 75.0 & 72.9 \\
3 & 16 & 4/9 & 79.2 & 77.1 \\
4 & 16 & 0/9 & 75.0 & 72.9 \\
5 & 16 & 3/9 & 81.2 & 77.1 \\
6 & 16 & 8/9 & 91.7 & 85.4 \\
7 & 16 & 4/9 & 66.7 & 66.7 \\
8 & 16 & 3/9 & 81.2 & 77.1 \\
9 & 16 & 4/9 & 60.4 & 68.8 \\
10 & 16 & 5/9 & 70.8 & 66.7 \\
\bottomrule
\end{longtable}

\noindent\textbf{Tab. 21.} Participants misclassified by both architectures in all three seeds. Parentheses give HY stage for PD participants; controls are not assigned HY 0.

\begin{longtable}[]{@{}
  >{\raggedright\arraybackslash}p{(\columnwidth - 2\tabcolsep) * \real{0.5000}}
  >{\raggedright\arraybackslash}p{(\columnwidth - 2\tabcolsep) * \real{0.5000}}@{}}
% (duplicate of Tab. paragraph) \caption{Participants misclassified by both architectures in all three seeds. Parentheses give HY stage for PD participants; controls are not assigned HY 0.}\tabularnewline
\toprule
\begin{minipage}[b]{\linewidth}\raggedright
\textbf{Persistent control false positives}
\end{minipage} & \begin{minipage}[b]{\linewidth}\raggedright
\textbf{Persistent PD false negatives}
\end{minipage} \\
\midrule
\endfirsthead
\toprule
\begin{minipage}[b]{\linewidth}\raggedright
\textbf{Persistent control false positives}
\end{minipage} & \begin{minipage}[b]{\linewidth}\raggedright
\textbf{Persistent PD false negatives}
\end{minipage} \\
\midrule
\endhead
\texttt{GaCo04}, \texttt{GaCo06}, \texttt{GaCo07}, \texttt{JuCo11}, \texttt{JuCo12}, \texttt{JuCo20}, \texttt{SiCo16}, \texttt{SiCo17}, \texttt{SiCo20}, \texttt{SiCo28} & \texttt{GaPt06} (2), \texttt{JuPt26} (2), \texttt{JuPt27} (2), \texttt{JuPt29} (2.5), \texttt{SiPt04} (2), \texttt{SiPt09} (2), \texttt{SiPt16} (2), \texttt{SiPt32} (2), \texttt{SiPt35} (2), \texttt{SiPt38} (2) \\
\bottomrule
\end{longtable}

The window-level sample totals vary because inner selection chooses different window contexts across tasks. Window observations are neither independent replications nor a fixed common sample across candidates. Fold composition and persistent-error tables are descriptive diagnostics; they were not used to select candidates or tune thresholds.

\hypertarget{appendix-c-lpgnet-optimisation-histories}{%
\section{Appendix C: LPGNet Optimisation Histories}\label{appendix-c-lpgnet-optimisation-histories}}

Figure~5 displays recording-stage training histories. For the \texttt{test} conditions, dashed validation curves are computed on outer-test participants and were used for training control; they are not independent generalisation curves. For the \texttt{inner} conditions, validation uses only inner-training participants. These histories document optimisation and early-stopping behaviour rather than providing additional evidence of test performance.

\includegraphics{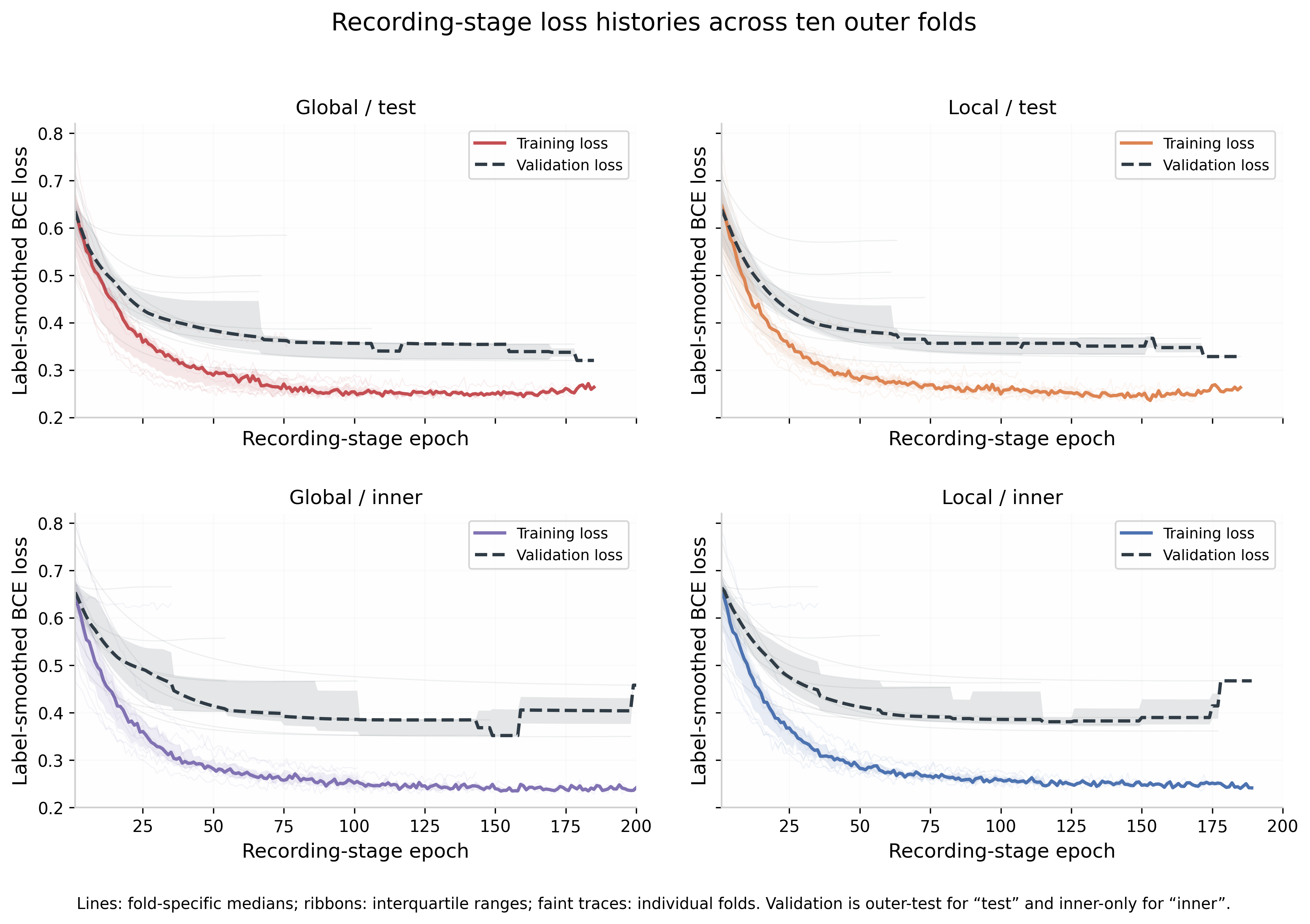}

\noindent\textbf{Fig. 5.} Recording-stage label-smoothed binary-cross-entropy histories across ten outer folds. Solid and dashed lines are fold-specific medians for training and validation loss, respectively; ribbons are interquartile ranges and faint traces are individual folds. At later epochs, summaries use only histories that reached that epoch. Validation is outer-test for the \texttt{test} conditions and inner-only for the \texttt{inner} conditions.

\hypertarget{references}{%
\section{References}\label{references}}

\begingroup\small\setlength{\parindent}{0pt}\setlength{\parskip}{2pt}\everypar{\hangindent=2em\hangafter=1 }

{[}1{]} Saeb S, Lonini L, Jayaraman A, Mohr DC, Kording KP. The need to approximate the use-case in clinical machine learning. \emph{GigaScience}. 2017;6(5):gix019. \href{https://doi.org/10.1093/gigascience/gix019}{doi:\texttt{10.1093/gigascience/gix019}.}

{[}2{]} Chaibub Neto E, Pratap A, Perumal TM, Tummalacherla M, Snyder P, Bot BM, Trister AD, Friend SH, Mangravite L, Omberg L. Detecting the impact of subject characteristics on machine learning-based diagnostic applications. \emph{NPJ Digit Med}. 2019;2:99. \href{https://doi.org/10.1038/s41746-019-0178-x}{doi:\texttt{10.1038/s41746-019-0178-x}.}

{[}3{]} Alle S, Deva Priyakumar U. Linear prediction residual for efficient diagnosis of Parkinson's disease from gait. In: \emph{Medical Image Computing and Computer Assisted Intervention -- MICCAI 2021}. Lecture Notes in Computer Science, vol. 12905. Springer; 2021. p. 614--623. \href{https://doi.org/10.1007/978-3-030-87240-3_59}{doi:\texttt{10.1007/978-3-030-87240-3\_59}.}

{[}4{]} Yogev G, Giladi N, Peretz C, Springer S, Simon ES, Hausdorff JM. Dual tasking, gait rhythmicity, and Parkinson's disease: Which aspects of gait are attention demanding? \emph{Eur J Neurosci}. 2005;22:1248--1256. \href{https://doi.org/10.1111/j.1460-9568.2005.04298.x}{doi:\texttt{10.1111/j.1460-9568.2005.04298.x}.}

{[}5{]} Frenkel-Toledo S, Giladi N, Peretz C, Herman T, Gruendlinger L, Hausdorff JM. Treadmill walking as an external pacemaker to improve gait rhythm and stability in Parkinson's disease. \emph{Mov Disord}. 2005;20(9):1109--1114. \href{https://doi.org/10.1002/mds.20507}{doi:\texttt{10.1002/mds.20507}.}

{[}6{]} Hausdorff JM, Lowenthal J, Herman T, Gruendlinger L, Peretz C, Giladi N. Rhythmic auditory stimulation modulates gait variability in Parkinson's disease. \emph{Eur J Neurosci}. 2007;26:2369--2375. \href{https://doi.org/10.1111/j.1460-9568.2007.05810.x}{doi:\texttt{10.1111/j.1460-9568.2007.05810.x}.}

{[}7{]} Hausdorff J. \emph{Gait in Parkinson's Disease}. Version 1.0.0. PhysioNet; 2008. \href{https://doi.org/10.13026/C24H3N}{doi:\texttt{10.13026/C24H3N}.}

{[}8{]} Ertuğrul ÖF, Kaya Y, Tekin R, Almalı MN. Detection of Parkinson's disease by shifted one dimensional local binary patterns from gait. \emph{Expert Syst Appl}. 2016;56:156--163. \href{https://doi.org/10.1016/j.eswa.2016.03.018}{doi:\texttt{10.1016/j.eswa.2016.03.018}.}

{[}9{]} Mittra Y, Rustagi V. Classification of subjects with Parkinson's disease using gait data analysis. In: \emph{2018 International Conference on Automation and Computational Engineering}. 2018. p. 84--89. \href{https://doi.org/10.1109/ICACE.2018.8687022}{doi:\texttt{10.1109/ICACE.2018.8687022}.}

{[}10{]} El Maachi I, Bilodeau GA, Bouachir W. Deep 1D-Convnet for accurate Parkinson disease detection and severity prediction from gait. \emph{Expert Syst Appl}. 2020;143:113075. \href{https://doi.org/10.1016/j.eswa.2019.113075}{doi:\texttt{10.1016/j.eswa.2019.113075}.}

{[}11{]} Zhao A, Qi L, Li J, Dong J, Yu H. A hybrid spatio-temporal model for detection and severity rating of Parkinson's disease from gait data. \emph{Neurocomputing}. 2018;315:1--8. \href{https://doi.org/10.1016/j.neucom.2018.03.032}{doi:\texttt{10.1016/j.neucom.2018.03.032}.}

{[}12{]} Nguyen DMD, Miah M, Bilodeau GA, Bouachir W. Transformers for 1D signals in Parkinson's disease detection from gait. In: \emph{International Conference on Pattern Recognition}. 2022. p. 5089--5095. \href{https://doi.org/10.1109/ICPR56361.2022.9956330}{doi:\texttt{10.1109/ICPR56361.2022.9956330}.}

{[}13{]} Naimi S, Bouachir W, Bilodeau GA. 1D-convolutional transformer for Parkinson disease diagnosis from gait. \emph{Neural Comput Appl}. 2024;36:1947--1957. Published online in 2023. \href{https://doi.org/10.1007/s00521-023-09193-6}{doi:\texttt{10.1007/s00521-023-09193-6}.}

{[}14{]} Naimi S, Bouachir W, Bilodeau GA. HCT: Hybrid Convnet-Transformer for Parkinson's disease detection and severity prediction from gait. In: \emph{2023 International Conference on Machine Learning and Applications (ICMLA)}. 2023. p. 814--819. \href{https://doi.org/10.1109/ICMLA58977.2023.00119}{doi:\texttt{10.1109/ICMLA58977.2023.00119}.}

{[}15{]} Naimi S, Said A, Bouachir W, Bilodeau GA. InceptoFormer: A multi-signal neural framework for Parkinson's disease severity evaluation from gait. \emph{arXiv:2508.04540}. 2025. \url{https://arxiv.org/abs/2508.04540}

{[}16{]} Salimi-Badr A, Veisi M, Berangi S. An explainable method based on sinc filters to diagnose Parkinson's disease severity by gait cycle analysis. \emph{Discov Artif Intell}. 2026;6:819. \href{https://doi.org/10.1007/s44163-026-01993-8}{doi:\texttt{10.1007/s44163-026-01993-8}.}

{[}17{]} Varma S, Simon R. Bias in error estimation when using cross-validation for model selection. \emph{BMC Bioinformatics}. 2006;7:91. \href{https://doi.org/10.1186/1471-2105-7-91}{doi:\texttt{10.1186/1471-2105-7-91}.}

{[}18{]} Cawley GC, Talbot NLC. On over-fitting in model selection and subsequent selection bias in performance evaluation. \emph{J Mach Learn Res}. 2010;11:2079--2107. \url{https://jmlr.org/papers/v11/cawley10a.html}

{[}19{]} Zhang J, Zhang Y, Weng Y, Hosseini AA, Wang B, Dening T, Fan W, Xiao W. Applications of machine learning for computer-aided diagnosis of Parkinson's disease: Progress and benchmark case study. \emph{Artif Intell Rev}. 2025;58:357. \href{https://doi.org/10.1007/s10462-025-11347-y}{doi:\texttt{10.1007/s10462-025-11347-y}.}

{[}20{]} Hochreiter S, Schmidhuber J. Long short-term memory. \emph{Neural Comput}. 1997;9(8):1735--1780. \href{https://doi.org/10.1162/neco.1997.9.8.1735}{doi:\texttt{10.1162/neco.1997.9.8.1735}.}

{[}21{]} Gu A, Dao T. Mamba: Linear-time sequence modeling with selective state spaces. \emph{arXiv:2312.00752}. Revised 2024. \url{https://arxiv.org/abs/2312.00752}

{[}22{]} Li W, Chang S, Zhu L, Bao Y, Liu T, Wang H, Lin GN. SubGaitNet: A decision-oriented and interpretable AI framework for robust GRF-based gait assessment in neurological and musculoskeletal care. \emph{medRxiv}. 2026. \href{https://doi.org/10.64898/2026.06.30.26356903}{doi:\texttt{10.64898/2026.06.30.26356903}.}

{[}23{]} Vimalajeewa D, McDonald E, Tung M, Vidakovic B. Parkinson's disease diagnosis with gait characteristics extracted using wavelet transforms. \emph{IEEE J Transl Eng Health Med}. 2023;11:271--281. \href{https://doi.org/10.1109/JTEHM.2023.3272796}{doi:\texttt{10.1109/JTEHM.2023.3272796}.}

{[}24{]} Nguyen DMD, Do HT, Tran NM, Chu LK, Dao TA, Nguyen LM, Dang KT, Nguyen TTT, Le TD, Nguyen VH, Danh CD. Motion2Meaning: A clinician-centered framework for contestable LLM in Parkinson's disease gait interpretation. \emph{arXiv:2512.08934}. 2025. \url{https://arxiv.org/abs/2512.08934}

{[}25{]} Zhao A, Dong J, Li J, Qi L, Zhou H. Associated spatio-temporal capsule network for gait recognition. \emph{IEEE Trans Multimed}. 2022;24:846--860. \href{https://doi.org/10.1109/TMM.2021.3060280}{doi:\texttt{10.1109/TMM.2021.3060280}.}

{[}26{]} Zhao A, Li J, Qi L, Zhang Q, Li N, Wang X, Zhou H. Multimodal gait recognition for neurodegenerative diseases. \emph{IEEE Trans Cybern}. 2022;52(9):9439--9453. \href{https://doi.org/10.1109/TCYB.2021.3056104}{doi:\texttt{10.1109/TCYB.2021.3056104}.}

\endgroup

\end{document}